\documentclass[10pt,twocolumn,letterpaper]{article}

\usepackage[pagenumbers]{cvpr} 

\usepackage{currfile} 

\usepackage{caption} 

\newcommand{\tit}[1]{\smallbreak\noindent\textbf{#1.}}
\newcommand{\tinytit}[1]{\noindent\textbf{#1.}}

\newcommand{\ours}{JAMES\xspace}

\newcommand{\jtxt}{J-Txt\xspace}
\newcommand{\jimg}{J-Image\xspace}
\newcommand{\jlist}{J-List\xspace}

\newcommand{\notrun}{\textcolor{red}{n.r.}}
\usepackage{dsfont}
\newcommand{\ind}{\mathds{1}}
\usepackage{colortbl}
\usepackage{tabularx}
\definecolor{ourcolor}{RGB}{225,238,252}
\definecolor{groupcolor}{gray}{0.92}
\makeatletter
\newcount\jl@bandcell
\newcommand{\tabedge}{\global\let\jl@bandedge\@ne}
\newcommand{\jl@bandfix}{%
  \global\advance\jl@bandcell\@ne
  \ifnum\jl@bandcell=\@ne \@tempdimb\z@ \fi
  \ifx\jl@bandedge\@ne \@tempdimc\z@ \global\let\jl@bandedge\relax \fi}
\newcommand{\jl@band}[1]{\rowcolor{#1}%
  \noalign{\global\jl@bandcell\z@ \global\let\jl@bandedge\relax \g@addto@macro\CT@row@color{\jl@bandfix}}}
\newcommand{\ourcolor}{\jl@band{ourcolor}}
\newcommand{\groupcolor}{\jl@band{groupcolor}}
\makeatother
\newcommand{\sbest}[1]{\underline{#1}}
\newcommand{\showcol}[1]{#1}
\newcommand{\hidecol}[1]{}
\newcommand{\colLLaVAXIII}[1]{\showcol{#1}}
\newcommand{\colGemmaXXVII}[1]{\hidecol{#1}}

\AtBeginDocument{%
    \crefname{table}{Table}{Tables}
    \Crefname{table}{Table}{Tables}
    \crefname{section}{Sec.}{Sec.}
    \crefname{appendix}{Sec.}{Sec.}
    \Crefname{appendix}{Sec.}{Sec.}
    \crefname{subappendix}{Sec.}{Sec.}
    \Crefname{subappendix}{Sec.}{Sec.}
    \crefname{subsubappendix}{Sec.}{Sec.}
    \Crefname{subsubappendix}{Sec.}{Sec.}
}

\definecolor{cvprblue}{rgb}{0.21,0.49,0.74}
\usepackage[pagebackref,breaklinks,colorlinks,allcolors=cvprblue]{hyperref}

\def\confName{CVPR}
\def\confYear{2027}

\title{When Text Lies, Patches Don't:\\Jacobian Lenses for Object Hallucination Detection in Multimodal LLMs}

\makeatletter
\patchcmd{\@maketitle}{\vskip .375in}{\vskip .05in}{}{\typeout{WARNING: title-block patch 1 failed}}
\patchcmd{\@maketitle}{\vspace*{12pt}}{\vspace*{2pt}}{}{\typeout{WARNING: title-block patch 2 failed}}
\patchcmd{\@maketitle}{\vspace*{24pt}}{\vspace*{12pt}}{}{\typeout{WARNING: title-block patch 3 failed}}
\patchcmd{\@maketitle}{\vskip .5em}{}{}{\typeout{WARNING: title-block patch 4 failed}}
\makeatother

\author{Davide Bucciarelli$^{1,2,3}$ \quad
Chongzhe Zhang$^{3,4}$ \quad Driton Salihu$^{3}$\\
Marcella Cornia$^{1}$ \quad Lorenzo Baraldi$^{1}$ \quad Feng Liu$^{3}$\\[8pt]
$^1$University of Modena and Reggio Emilia, Italy \quad $^2$University of Pisa, Italy\\[-2pt]
$^3$AI Reliability Lab, Huawei Heisenberg Research Center, Munich, Germany\\[-2pt]
$^4$Technical University of Berlin, Germany\\[-1pt]
{\tt\small $^1$\{name.surname\}@unimore.it, $^2$\{name.surname\}@phd.unipi.it, $^3$\{name.surname\}@huawei.com}
}

\begin{document}
\maketitle
\begin{abstract}
While Multimodal Large Language Models (MLLMs) exhibit remarkable capabilities, they remain prone to hallucinating nonexistent objects when describing visual scenes. A natural approach to detect such hallucinations is to inspect intermediate hidden states via representation lenses to verify whether a generated object is genuinely supported by visual evidence. However, existing approaches fail when applied to visual tokens, which are typically masked from the language-modeling loss during training and follow a distribution misaligned with that of textual tokens. In this work, we decode intermediate visual representations by introducing a closed-form Jacobian lens that maps visual tokens to the vocabulary space by computing the sensitivity of supervised textual outputs with respect to intermediate visual states. Across semantic segmentation evaluations, our lens decodes object content with substantially higher accuracy than existing representation lenses throughout the network. We then show that multi-layer visual evidence extracted via our lens, paired with a text-side decoding state, provides strong complementary signals for object hallucination detection. Combining both sources with a lightweight linear classifier, our detector, \textbf{\ours} (\textbf{JA}cobian \textbf{ME}ntion \textbf{S}corer), achieves state-of-the-art performance on COCO (up to 95.6 AUROC) and generalizes zero-shot to Objects365 and Pascal VOC, outperforming 14 recent competitors across six different MLLM backbones. Code and checkpoints are publicly available \href{https://aimagelab.github.io/JAMES/}{here}.
\end{abstract}    
\section{Introduction}
\label{sec:intro}
\suppressfloats[t]
\begin{figure}[t]
  \centering
  \includegraphics[width=\linewidth]{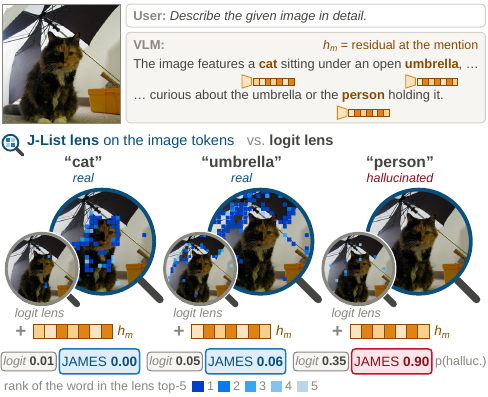}
  \vspace{-0.5cm}
  \caption{\textbf{\jlist vs.\ Logit Lens on a generated caption.} For each object mention in the generated caption, we highlight the patches where the word appears in the top-5 lens readouts (color reflects token rank). 
Unlike the Logit Lens, our \textbf{\jlist} clearly localizes real objects while remaining silent on the hallucinated one. 
Pairing this visual evidence with the mention's textual decoding state ($h_m$) enables \textbf{\ours} to accurately estimate the hallucination probability $p(\text{halluc.})$ and separate real from hallucinated mentions.}
  \label{fig:teaser}
  \vspace{-0.4cm}
\end{figure}

Multimodal Large Language Models (MLLMs)~\cite{liu2024improved,gemma3,qwen35} have achieved remarkable fluency in visual reasoning and open-ended image description~\cite{bucciarelli2024personalizing,caffagni2026mind}. 
Yet, their reliability remains undermined by object hallucinations, the tendency to confidently generate descriptions of entities that are absent from the visual input~\cite{rohrbach2018chair,wang2023amber}. 
A growing body of work suggests that these failures can be traced back to how the language backbone processes and reads intermediate visual tokens across layers~\cite{jiang2025projectaway,phukan2025contextuallens,fan2026embedlens}: if the model fails to extract or attend to the visual evidence encoded in image patches, generation drifts toward unimodal language priors and spurious co-occurrences~\cite{rohrbach2018chair,li2023pope}. Detecting which mentions are hallucinated is thus key to deploying MLLMs reliably.

Despite this connection, existing hallucination detectors rarely decode intermediate visual content with expressive tools. 
Most methods rely exclusively on textual decoding states~\cite{suo2026hire,wu2026truthlens,zhang2026vibprobe} or vision--text attention patterns~\cite{fieback2024metatoken,zohrabi2026haloprobe,samuel2026uniprobe}, leaving the semantics encoded in image tokens under-examined. 
Even approaches inspecting image patches fall back on visual--textual similarity~\cite{phukan2025contextuallens,glsim} or on the training-free Logit Lens~\cite{nostalgebraist2020logitlens,jiang2025projectaway}, which decodes a hidden state with the final unembedding matrix as if it came from the last layer. 
Yet intermediate layers are misaligned with the vocabulary, making this readout unreliable, while similarity captures geometric proximity without decoding token content. 
Consequently, substantial visual evidence goes unread, especially in early and middle layers. 

Meanwhile, recent advances in mechanistic interpretability have introduced more expressive paradigms for decoding hidden states, ranging from Sparse Autoencoders (SAEs)~\cite{bricken2023monosemanticity,huben2024sparse} and LLM-based Activation Oracles~\cite{karvonen2026activation,bauer2026building} to output-centric linearizations such as the Jacobian Lens (J-Lens)~\cite{gurnee2026workspace}, which translates intermediate representations through their direct causal sensitivity on the model's final output. However, adapting these tools to MLLM visual tokens faces a fundamental obstacle: while SAEs and Activation Oracles require costly training and inference, fitting gradient- or distillation-based lenses~\cite{gurnee2026workspace,belrose2023tunedlens} on visual positions fails because image tokens are often masked from the language-modeling loss during training~\cite{liu2023llava,liu2024improved}. Their final-layer states are thus unaligned with the vocabulary, an uninformative target for lens estimation.

We bridge this gap by introducing \textbf{\jlist}, a closed-form Jacobian lens designed to decode intermediate visual tokens in MLLMs. 
Our key insight is to decouple the source and target positions of the input--output Jacobian: we measure how intermediate visual patch states causally steer the final-layer representations of supervised assistant tokens. 
By estimating this Jacobian under a visually dense object-listing prompt on just 100 unlabeled images, \jlist recovers sharp, spatially localized object semantics from the very first layers across diverse MLLM architectures (\cref{fig:teaser}).

Building on \jlist, we propose \textbf{\ours} (\textbf{JA}cobian \textbf{ME}ntion \textbf{S}corer), a lightweight and data-efficient hallucination detector that unifies two complementary signals for each generated object mention: \textit{(i)} multi-layer visual evidence, measuring how strongly and how widely \jlist decodes the mention across the image patches, and \textit{(ii)} a compact decoding-state representation extracted at the textual position of the mention, capturing the language-side context driving its generation.

Experimentally, we first evaluate \jlist as a readout of visual tokens, measuring how well its per-patch decodings match COCO segmentation masks across all layers of six MLLMs from the LLaVA-1.5~\cite{liu2024improved}, Gemma-3~\cite{gemma3}, and Qwen3.5~\cite{qwen35} families: \jlist is the most accurate lens in early and middle layers (\cref{fig:seg_layers}). 
We then compare \ours against 14 zero-shot and learned hallucination detectors. Trained on 500 COCO~\cite{lin2014coco} images, \ours obtains the best AUROC and AUPR on COCO for all six models, and transfers zero-shot to Objects365~\cite{shao2019objects365} and Pascal VOC~\cite{everingham2010pascal} without refitting.

\noindent In summary, our main contributions are as follows:
\begin{itemize}[nosep,leftmargin=*]
  \item We propose \textbf{\jlist}, a Jacobian lens tailored for visual tokens, which decouples visual sources from supervised textual targets under an object-listing prompt to accurately decode intermediate image patches in closed form.
  \item We introduce \textbf{\ours}, a hallucination detector that combines \jlist visual evidence with textual decoding states via logistic regression on 500 calibration images.
  \item We show that \ours outperforms 14 recent competitors on COCO across six MLLMs and ranks first in 11 of 12 zero-shot transfers to Objects365 and Pascal VOC, while \jlist decodes visual tokens more accurately than existing lenses in early and middle layers.
\end{itemize}

\section{Related Work}
\label{sec:related_work}

\tinytit{Multimodal large language models}
Multimodal Large Language Models (MLLMs) extend LLMs with visual perception~\cite{Caffagni2024TheRO}.
Images are encoded into continuous features and mapped into the LLM input space as a sequence of visual tokens that are processed in the same stream as text. LLaVA~\cite{liu2023llava,liu2024improved} established the most widely adopted design: image features from CLIP~\cite{Radford2021LearningTV} are projected by an MLP into the embedding space of a Vicuna LLM~\cite{vicuna2023}. Among more recent families, Gemma-3~\cite{gemma3} applies bidirectional attention among its 256 image tokens, while Qwen3.5~\cite{qwen35} is natively multimodal from the first stage of pre-training and interleaves linear- and full-attention layers. Despite these advances, all these models are prone to object hallucination~\cite{rohrbach2018chair,li2023pope,compagnoni2025mitigating,poppi2026countervid}. As \jlist is fitted in closed form per model, \ours applies to all of them despite their architectural differences.

\tit{Interpreting hidden states}
Recent mechanistic interpretability tools decode hidden states either by decomposing them via Sparse Autoencoders~\cite{bricken2023monosemanticity,huben2024sparse,pach2025sparse,zhao2026cascaded}, or by verbalizing them through auxiliary LLMs~\cite{karvonen2026activation,bauer2026building}.
Both, however, require costly training and inference.
Lighter approaches, termed lenses, map intermediate representations directly to vocabulary distributions.
The Logit Lens~\cite{nostalgebraist2020logitlens} applies the final unembedding layer to intermediate hidden states, and the Tuned Lens~\cite{belrose2023tunedlens} improves its fidelity with an affine translator distilled towards the final-layer distribution.
The J-Lens~\cite{gurnee2026workspace} instead obtains this translator as the average Jacobian of the final layer states with respect to intermediate ones. 
These lenses, designed for textual positions, have been adapted to visual encoders~\cite{hawrani2026vlm,saini2026jld}; on MLLM visual tokens, their readouts become interpretable only progressively with depth~\cite{neo2025towards}.
Among multimodal alternatives, EmbedLens~\cite{fan2026embedlens} ranks the vocabulary by the similarity between visual tokens and the input embedding matrix, while LatentLens~\cite{krojer2026latentlens} matches them against contextual text representations extracted from a prebuilt reference corpus.
Differently from these works, we fit the J-Lens from visual sources to supervised response targets, reading how visual tokens shape the response without requiring any external reference corpus.

\begin{figure*}[t]
  \centering
  \includegraphics[width=\textwidth]{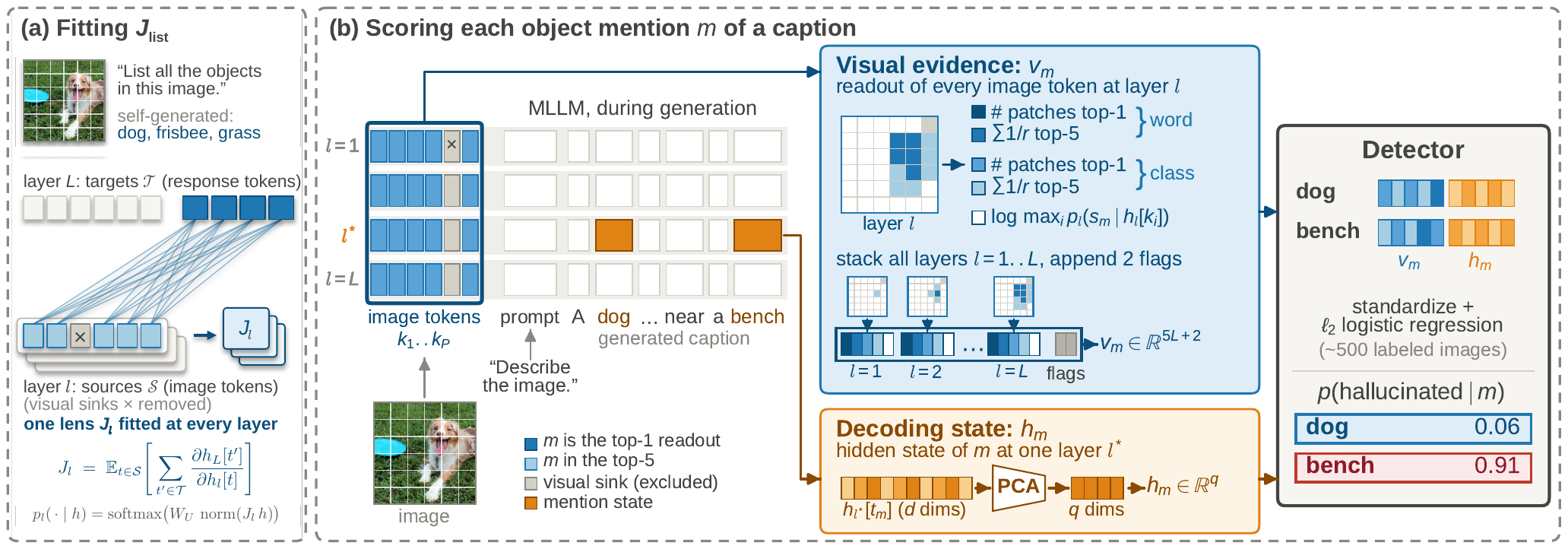}
  \vspace{-0.6cm}
  \caption{\textbf{Overview of \ours.} \textbf{(a)} \jlist is fitted on images paired with the object lists generated by the MLLM. \textbf{(b)} Each mention $m$ of a generated caption is described by the visual evidence $v_m$, read by \jlist on the image patches at every layer, and by the decoding state $h_m$ at its position; a logistic regression on $[v_m, h_m]$ classifies it as grounded or hallucinated.}
  \label{fig:method}
  \vspace{-0.3cm}
\end{figure*}

\tit{Object hallucination detection}
Beyond mitigation through decoding~\cite{leng2024mitigating,huang2024opera} or hidden-state editing~\cite{duan2025truthprint,lin2026hulluedit}, hallucinations can be detected zero-shot or via learned probes. 
Many approaches rely on text-side or cross-modal routing signals: zero-shot heuristics track instruction influence~\cite{lai2026inslen}, prefix reliance~\cite{hasanebrahimi2026viser}, or intra-text attention~\cite{hoangxuan2025pas}, whereas learned detectors classify mentions from vision--text attention statistics~\cite{fieback2024metatoken,zohrabi2026haloprobe,shoby2026overthinking,wen2026cadmp} or text-token hidden states~\cite{suo2026hire,wu2026truthlens,zhang2026vibprobe,samuel2026uniprobe}. 
Since these methods never decode image tokens, they capture visual evidence only indirectly. 
Closest to ours, ProjectAway~\cite{jiang2025projectaway} reads image patches with the Logit Lens, which struggles on misaligned intermediate layers, while Contextual lens~\cite{phukan2025contextuallens} and GLSim~\cite{glsim} only measure their similarity to the mention. 
In contrast, \ours decodes image tokens at every layer through \jlist and pairs this visual evidence with the decoding state of the mention.

\section{Method}
\label{sec:method}

We first recall the standard J-Lens (\cref{sec:prelim}), then describe how we fit it on visual tokens, obtaining \jlist, and which design choices matter (\cref{sec:jimage}).
Finally, we show how the resulting readouts become \ours, our object-level hallucination detector, when combined with the decoding state of each mention (\cref{sec:detector}); \cref{fig:method} gives an overview.

\subsection{Preliminaries: Lenses on the Residual Stream}
\label{sec:prelim}
\emph{Representation lenses}~\cite{nostalgebraist2020logitlens, belrose2023tunedlens} decode intermediate hidden states into distributions over the vocabulary $\mathcal{V}$. 
Formally, consider a decoder-only transformer with $L$ layers, residual stream states $h_l[t] \in \mathbb{R}^d$ at layer $l \in \{1, \dots, L\}$ and token position $t$, final layer normalization $\mathrm{norm}(\cdot)$, and unembedding matrix $W_U \in \mathbb{R}^{|\mathcal{V}| \times d}$. 
At the final layer $L$, the model maps $h_L[t]$ to next-token probabilities via $\mathrm{softmax}(W_U\,\mathrm{norm}(h_L[t]))$. 
However, the same readout is unreliable on an intermediate state $h_l[t]$ ($l < L$), whose representation is misaligned with the unembedding basis. 
To overcome this, a lens introduces a layer-specific translator $T_l : \mathbb{R}^d \to \mathbb{R}^d$ that projects intermediate states into the final-layer basis prior to unembedding:
\begin{equation}
  p_l(\cdot \mid h_l[t]) = \mathrm{softmax}\big(W_U\,\mathrm{norm}(T_l(h_l[t]))\big).
  \label{eq:lens}
\end{equation}

In this work, we build upon the J-Lens~\cite{gurnee2026workspace}, which derives $T_l$ from the network itself by linearizing its forward computation: $T_l(h) = J_l h$, where $J_l \in \mathbb{R}^{d \times d}$ is a single, context-independent matrix given by the expected input--output Jacobian between layer $l$ and the final layer $L$:
\begin{equation}
  J_l = \mathop{\mathbb{E}}_{\substack{x \sim \mathcal{D}\\ t \in \mathcal{S}(x)}} \sum_{\substack{t' \in \mathcal{T}(x)\\ t' \ge t}} \frac{\partial h_L[t']}{\partial h_l[t]},
  \label{eq:jlens}
\end{equation}
where $\mathcal{D}$ is a reference corpus, and $\mathcal{S}(x)$ and $\mathcal{T}(x)$ are the sets of \emph{source} and \emph{target} token positions of an input sequence $x$.
Summing over all downstream positions $t' \ge t$ captures both the effect of $h_l[t]$ on its own position and the attention-mediated effects on later ones.
Hence, $J_l h_l[t]$ decodes not only the next token at step $t$, but also the concepts that $h_l[t]$ steers the model to generate afterwards.
In practice, $J_l$ is obtained in closed form, without any optimization: each backward pass, on a batch of $b$ copies of the sequence, injects one-hot gradients on $b$ dimensions of $h_L$ at all target positions at once, yielding $b$ rows of $J_l$ for every layer, so that $\lceil d / b \rceil$ passes per sequence suffice.
Averaged over $\mathcal{D}$, the lens reads what a state tends to elicit across inputs, even if never verbalized~\cite{gurnee2026workspace}.

In its original formulation~\cite{gurnee2026workspace}, the J-Lens is fitted on text alone: $\mathcal{D}$ is a generic web-text corpus, and both $\mathcal{S}(x)$ and $\mathcal{T}(x)$ contain all positions except the leading ones, which act as attention sinks.
    We refer to this estimator as the text J-Lens, $J^{\text{txt}}_l$ (\jtxt).

\subsection{\jlist: A Jacobian Lens for Visual Tokens}
\label{sec:jimage}

In MLLMs, the image enters the residual stream of the language model as a sequence of visual tokens, projected from the features of a visual encoder.
Since visual representations follow a markedly different distribution from textual ones~\cite{venhoff2025toolate, li2026unseen, fan2026embedlens}, a lens fitted on text would transport them poorly, and the lens must be estimated on visual states.
The natural extension would be to fit Eq.~\eqref{eq:jlens} on multimodal sequences $x$, composed of an image, an instruction prompt, and the response generated by the model itself, keeping all positions as both sources and targets, as in \jtxt.
However, visual tokens would then also act as targets, and since the language-modeling loss is masked on them~\cite{liu2023llava}, their final-layer states are not aligned with the vocabulary and would provide an uninformative signal; the same would hold with both sets restricted to the visual positions.

To address this, we decouple sources and targets (\cref{fig:method}a).
The source set $\mathcal{S}(x)$ contains the visual positions. Mirroring the removal of leading sink positions in~\cite{gurnee2026workspace}, we discard visual sinks~\cite{darcet2024vision,kang2025see} from the computation of the average (details in~\cref{sec:suppl_impl_lens}), but keep them in the forward pass to preserve the attention distribution.
The target set $\mathcal{T}(x)$ contains the positions of the assistant response, which are supervised during training and thus decodable through $W_U$.
Since every response token follows the image in the sequence, the causal constraint $t' \ge t$ of Eq.~\eqref{eq:jlens} is automatically satisfied for all $(t, t') \in \mathcal{S}(x) \times \mathcal{T}(x)$, lifting the restriction.
This yields a visual lens $J_l^{\text{vis}}$ that measures how each visual state shapes the generated text: all patches are evaluated against the exact same target set $\mathcal{T}(x)$, removing the positional bias of Eq.~\eqref{eq:jlens} where earlier sources aggregate over more targets.

A second limitation lies in the responses, which determine the concepts the targets carry.
Free-form captions spend many positions on function words and syntactic filler -- tokens that carry no visual concept and dilute the signal of those that do.
We therefore instruct the model to list the objects in the image, so that most target positions explicitly name a concept directly grounded in the visual input.
We denote by \jlist ($J_l^{\text{list}}$) this visual estimator fitted on self-generated object lists, and by \jimg the one fitted instead on standard descriptive captions.

\subsection{From Lens Readouts to Hallucination Detection}
\label{sec:detector}

\begin{figure*}[t]
  \centering
  \includegraphics[width=\textwidth]{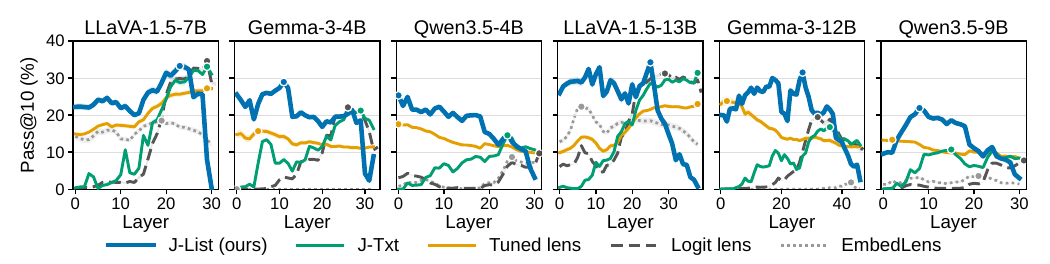}
  \vspace{-0.6cm}
  \caption{\textbf{Segmentation performance by layer.} Pass@10 (\%) of \jlist, the text J-Lens (\jtxt)~\cite{gurnee2026workspace}, the Tuned Lens~\cite{belrose2023tunedlens}, the Logit Lens~\cite{nostalgebraist2020logitlens} and EmbedLens~\cite{fan2026embedlens} for each layer of six MLLMs. \jlist is the most accurate lens in early and middle layers.}
  \label{fig:seg_layers}
  \vspace{-0.3cm}
\end{figure*}

Given an image and a description generated by the MLLM, \ours classifies each object mention $m$, \ie~a word of the description that names an object, as visually grounded or hallucinated (\cref{fig:method}b).
We denote by $s_m \in \mathcal{V}$ the first generated sub-token of $m$ and by $t_m$ its position in the sequence.
The detector is a logistic regression, trained on a small labeled calibration set, on two feature vectors: the visual evidence $v_m$, read by \jlist on the image patches at every layer, and the decoding state $h_m$ at $t_m$.

\tit{Visual evidence}
Intuitively, a grounded mention should surface in the readouts of the patches that depict it, while a hallucinated one should find no such support.
Let $x$ be the sequence formed by the image, the prompt, and the generated description, and $\mathcal{S}(x) = \{k_1, \dots, k_P\}$ its non-sink visual positions.
At every layer $l$, we read each visual state $h_l[k_i]$ through \jlist as
\begin{equation}
  p_l(\cdot \mid h_l[k_i]) = \mathrm{softmax}\big(W_U\,\mathrm{norm}(J^{\text{list}}_l\, h_l[k_i])\big),
  \label{eq:jlist_readout}
\end{equation}
and denote by $\operatorname{top}_r(k_i, l)$ the token with the $r$-th highest probability under $p_l(\cdot \mid h_l[k_i])$.
A mention can surface in the readouts under several versions, and not all of them are single tokens of the vocabulary.
We thus collect two token sets: the \emph{lexical set} $V_m$, with the single-token forms of $m$, and the \emph{synonym set} $S_m$, with the single-token synonyms of its object category.
For a multi-token mention, $V_m$ is empty and the evidence relies on $S_m$; when $S_m$ is empty as well, we fall back to the first sub-token, $V_m = \{s_m\}$.

The first feature verifies whether at least one patch encodes the mention.
Similarly to ProjectAway~\cite{jiang2025projectaway}, which reads image patches with the Logit Lens, it is the maximum log-probability of $s_m$ over the image:
\begin{equation}
  c^{(l)}_m = \log \max_{1 \le i \le P} \, p_l(s_m \mid h_l[k_i]).
  \label{eq:co}
\end{equation}
A single peak, however, does not reveal how much of the image supports the mention.
We measure it with two counters of the patches whose readout falls in a token set $V \in \{V_m, S_m\}$, either as the top-1 token or, weighted by rank, among the top-5:
\begin{equation}
  \begin{aligned}
    N^{(l)}_{1}(V) &= \sum_{i=1}^P \ind\big[\operatorname{top}_1(k_i, l) \in V\big], \\
    N^{(l)}_{5}(V) &= \sum_{i=1}^P \sum_{r=1}^5 \frac{1}{r}\,\ind\big[\operatorname{top}_r(k_i, l) \in V\big],
  \end{aligned}
  \label{eq:spatial_counters}
\end{equation}
whose range we compress as $\tilde{N}^{(l)}_{r}(V) = \log\big(1 + N^{(l)}_{r}(V)\big)$.

Since visual tokens become decodable at different depths depending on the model~\cite{neo2025towards}, we do not select layers by hand, but let the classifier weigh them.
At layer $l$, the features of $m$ form the vector
\begin{equation}
  v^{(l)}_m = \big[\, c^{(l)}_m,\; \tilde{N}^{(l)}_{1,5}(V_m),\; \tilde{N}^{(l)}_{1,5}(S_m) \,\big] \in \mathbb{R}^5,
  \label{eq:layer_vec}
\end{equation}
where $\tilde{N}^{(l)}_{1,5}$ denotes both counters.
The visual evidence $v_m \in \mathbb{R}^{5L + 2}$ concatenates $v^{(1)}_m, \dots, v^{(L)}_m$ with two binary flags, recording whether $m$ and its object category have single-token forms in $\mathcal{V}$, so that the classifier does not read the zero counters of an empty set as missing evidence.

\tit{Decoding state}
The visual evidence ignores how the model itself commits to the mention while generating it, a signal that detectors based on textual hidden states~\cite{suo2026hire} have shown to be indicative of hallucinations.
We capture it with the residual state $h_{l^*}[t_m]$ at a layer $l^*$.
To keep the feature space compact and limit overfitting, we project it onto the first $q$ principal components of the states of the calibration mentions, obtaining $h_m \in \mathbb{R}^q$.
The layer $l^*$ and the dimensionality $q$ are selected by cross-validation (\cref{sec:suppl_impl_detector}).

\tit{Hallucination classifier}
We concatenate the standardized features into $[v_m,\, h_m] \in \mathbb{R}^{5L + 2 + q}$ and train an $\ell_2$-regularized logistic regression to predict whether $m$ is hallucinated.
Since \jlist is computed once per model in closed form, training requires only the calibration set.

\begin{table}[t]
  \centering
  \caption{\textbf{Design space of the lens.} Visual token segmentation (Pass@10, \%) averaged over all layers (\emph{All}) and the first half (\emph{Early}). Here, $a \to b$ denotes sources $a$ and targets $b$ in Eq.~\eqref{eq:jlens}.
  Best in \textbf{bold}, second best \underline{underlined}.}
  \label{tab:design_space}
  \vspace{-0.2cm}
  \resizebox{\columnwidth}{!}{%
  \setlength{\tabcolsep}{1.22pt}
  \begin{tabular}{@{}l cc cc cc<{\tabedge}@{}}
    \toprule
    & \multicolumn{2}{c}{LLaVA-1.5-7B} & \multicolumn{2}{c}{Gemma-3-4B} & \multicolumn{2}{c}{Qwen3.5-4B} \\
    \cmidrule(lr){2-3}\cmidrule(lr){4-5}\cmidrule(l){6-7}
    Lens fitted with & All & Early & All & Early & All & Early \\
    \midrule
    \groupcolor
    \multicolumn{7}{@{}l}{\textit{Source $\to$ target}} \\
    text $\to$ text (\jtxt)~\cite{gurnee2026workspace} & 14.7 & 3.4 & 6.7 & 0.2 & 3.9 & 0.4 \\
    response $\to$ response & 13.9 & 2.4 & 6.2 & 0.1 & 4.0 & 0.6 \\
    all $\to$ all & 16.7 & 6.3 & 12.1 & 7.6 & 6.7 & 5.2 \\
    image $\to$ image & 15.7 & 5.0 & 11.0 & 8.2 & 5.8 & 4.6 \\
    image $\to$ response (\jimg) & 21.2 & 19.4 & 17.6 & 18.9 & \sbest{13.0} & 14.6 \\
    \midrule
    \groupcolor
    \multicolumn{7}{@{}l}{\textit{Variations of image $\to$ response}} \\
    \ourcolor
    $+$ list prompt (\jlist) & \sbest{24.4} & \textbf{22.5} & \textbf{19.7} & \textbf{22.7} & \textbf{17.3} & \sbest{20.9} \\
    $+$ random targets & 20.9 & 18.8 & 17.6 & 18.6 & 12.1 & 13.2 \\
    $+$ list prompt, random targets & 24.0 & \sbest{21.9} & \sbest{19.1} & \sbest{21.8} & \textbf{17.3} & \textbf{21.0} \\
    \midrule
    \groupcolor
    \multicolumn{7}{@{}l}{\textit{Baselines}} \\
    Logit Lens~\cite{nostalgebraist2020logitlens} & 13.3 & 1.6 & 8.7 & 1.8 & 2.6 & 1.8 \\
    EmbedLens~\cite{fan2026embedlens} & 15.6 & 14.6 & 0.0 & 0.0 & 2.7 & 1.2 \\
    Tuned Lens, image~\cite{belrose2023tunedlens} & 20.7 & 16.7 & 12.9 & 14.1 & \sbest{13.0} & 14.8 \\
    Tuned Lens, response~\cite{belrose2023tunedlens} & \textbf{25.4} & 19.1 & 8.1 & 10.6 & 11.5 & 11.0 \\
    \bottomrule
  \end{tabular}}
  \vspace{-0.4cm}
\end{table}

\begin{table*}[t]
  \centering
  \caption{\textbf{Hallucination detection on COCO.} AUROC (AUC) and AUPR with hallucinations as positives (AP) over all mentions of 5,000 held-out COCO images. \emph{Lens-based methods}: logistic regression on the visual evidence features $v_m$ read by each lens. Best in \textbf{bold}, second best \underline{underlined}.}
  \label{tab:coco_venue}
  \vspace{-0.3cm}
  \resizebox{\textwidth}{!}{%
  \setlength{\tabcolsep}{7.74pt}
  \begin{tabular}{@{}ll cc cc cc cc cc cc<{\tabedge}@{}}
    \toprule
   & & \multicolumn{2}{c}{LLaVA-1.5-7B} & \multicolumn{2}{c}{Gemma-3-4B} & \multicolumn{2}{c}{Qwen3.5-4B}\colLLaVAXIII{ & \multicolumn{2}{c}{LLaVA-1.5-13B}} & \multicolumn{2}{c}{Gemma-3-12B}\colGemmaXXVII{ & \multicolumn{2}{c}{Gemma-3-27B}} & \multicolumn{2}{c}{Qwen3.5-9B} \\
    \cmidrule(lr){3-4}\cmidrule(lr){5-6}\cmidrule(lr){7-8}\cmidrule(lr){9-10}\cmidrule(lr){11-12}\cmidrule(l){13-14}
    Method & Venue & AUC & AP & AUC & AP & AUC & AP & AUC & AP & AUC & AP & AUC & AP \\
    \midrule
    \groupcolor
    \multicolumn{14}{@{}l}{\textit{Zero-shot methods}} \\
    ProjectAway~\cite{jiang2025projectaway} & ICLR'25 & 74.7 & 46.0 & 63.5 & 25.6 & 68.5 & 34.9 \colLLaVAXIII{ & 71.5 & 39.5} & 63.9 & 26.1 \colGemmaXXVII{ & 69.6 & 33.8} & 67.4 & 34.4 \\
    Contextual lens~\cite{phukan2025contextuallens} & NAACL'25 & 86.0 & 62.9 & 78.6 & 45.0 & 80.8 & 49.8 \colLLaVAXIII{ & 85.0 & 59.3} & 81.0 & 42.7 \colGemmaXXVII{ & 78.9 & 38.8} & 80.8 & 51.6 \\
    GLSim~\cite{glsim} & NeurIPS'25 & 83.2 & 57.2 & 71.3 & 36.0 & 70.6 & 38.7 \colLLaVAXIII{ & 82.9 & 51.0} & 71.5 & 32.2 \colGemmaXXVII{ & 79.5 & 43.5} & 76.9 & 47.2 \\
    PAS~\cite{hoangxuan2025pas} & CVPR'26 & 82.5 & 51.3 & 65.8 & 24.4 & 68.7 & 31.6 \colLLaVAXIII{ & 80.6 & 42.8} & 69.7 & 26.0 \colGemmaXXVII{ & 71.9 & 29.2} & 68.4 & 30.0 \\
    InsLen~\cite{lai2026inslen} & ICML'26 & 81.1 & 51.9 & 46.0 & 16.4 & 76.9 & 41.3 \colLLaVAXIII{ & 82.5 & 48.9} & 63.8 & 24.8 \colGemmaXXVII{ & 61.0 & 23.6} & 73.9 & 36.1 \\
    VisER~\cite{hasanebrahimi2026viser} & EMNLP'26 & 79.6 & 51.0 & 62.8 & 22.3 & 66.3 & 28.8 \colLLaVAXIII{ & 80.0 & 45.7} & 65.0 & 22.6 \colGemmaXXVII{ & 70.0 & 27.8} & 66.8 & 29.9 \\
    \midrule
    \groupcolor
    \multicolumn{14}{@{}l}{\textit{Learned methods}} \\
    MetaToken~\cite{fieback2024metatoken} & VISAPP'25 & 89.0 & 68.2 & 80.6 & 43.8 & 80.6 & 48.4 \colLLaVAXIII{ & 88.7 & 64.9} & 80.4 & 42.0 \colGemmaXXVII{ & 81.5 & 43.8} & 81.6 & 49.7 \\
    HIRE (router)~\cite{suo2026hire} & ICLR'26 & 82.3 & 55.6 & 44.6 & 14.7 & 46.8 & 17.6 \colLLaVAXIII{ & 80.7 & 50.6} & 65.8 & 27.9 \colGemmaXXVII{ & 44.6 & 14.2} & 44.7 & 17.6 \\
    Overthinking~\cite{shoby2026overthinking} & CVPRF'26 & 87.2 & 64.4 & 81.0 & 46.4 & 68.6 & 36.4 \colLLaVAXIII{ & 86.1 & 58.9} & 80.8 & 42.4 \colGemmaXXVII{ & 79.7 & 43.1} & 78.2 & 45.0 \\
    VIB-Probe~\cite{zhang2026vibprobe} & ACL'26 & 89.7 & \sbest{71.4} & 91.2 & \sbest{71.2} & 93.0 & 77.5 \colLLaVAXIII{ & 90.1 & \sbest{70.3}} & 91.4 & \sbest{69.1} \colGemmaXXVII{ & 90.0 & 67.8} & \sbest{93.5} & \sbest{79.3} \\
    HaloProbe~\cite{zohrabi2026haloprobe} & ICML'26 & 90.5 & 70.5 & 90.9 & 69.8 & 91.6 & 73.5 \colLLaVAXIII{ & 89.6 & 67.1} & 89.9 & 64.6 \colGemmaXXVII{ & 89.0 & 63.5} & 91.2 & 72.6 \\
    TruthLens~\cite{wu2026truthlens} & ECCV'26 & \sbest{90.8} & 69.4 & 90.0 & 63.5 & 91.6 & 70.4 \colLLaVAXIII{ & \sbest{91.2} & 67.5} & \sbest{92.4} & 68.2 \colGemmaXXVII{ & \sbest{92.6} & \sbest{68.9}} & 92.0 & 72.4 \\
    UniProbe~\cite{samuel2026uniprobe} & arXiv'26 & 90.1 & 67.0 & \sbest{91.4} & 69.8 & 92.1 & 75.6 \colLLaVAXIII{ & 89.7 & 65.8} & 91.6 & 67.2 \colGemmaXXVII{ & 91.7 & 66.8} & 91.4 & 73.7 \\
    CADMP~\cite{wen2026cadmp} & arXiv'26 & 84.4 & 59.3 & 79.9 & 43.4 & 69.9 & 36.2 \colLLaVAXIII{ & 83.9 & 55.3} & 79.9 & 42.2 \colGemmaXXVII{ & 77.7 & 37.7} & 69.3 & 35.8 \\
    \midrule
    \groupcolor
    \multicolumn{14}{@{}l}{\textit{Lens-based methods (Ours)}} \\
    $v_m$ (Logit Lens)~\cite{nostalgebraist2020logitlens} &  & 84.9 & 64.3 & 89.4 & 63.5 & 89.8 & 73.4 \colLLaVAXIII{ & 86.1 & 62.7} & 90.1 & 65.3 \colGemmaXXVII{ & 89.6 & 66.7} & 87.6 & 69.0 \\
    $v_m$ (\jtxt)~\cite{gurnee2026workspace} &  & 87.4 & 67.8 & 89.8 & 68.7 & 91.5 & 76.5 \colLLaVAXIII{ & 87.1 & 63.6} & 89.2 & 63.3 \colGemmaXXVII{ & 88.5 & 63.2} & 89.9 & 73.3 \\
    $v_m$ (Tuned Lens)~\cite{belrose2023tunedlens} &  & 84.0 & 64.2 & 87.6 & 63.6 & 89.5 & 73.5 \colLLaVAXIII{ & 83.4 & 58.2} & 87.8 & 62.2 \colGemmaXXVII{ & 89.0 & 64.6} & 88.5 & 71.7 \\
    $v_m$ (\jlist) &  & 89.7 & 70.5 & 90.0 & 65.1 & \sbest{93.3} & \sbest{79.5} \colLLaVAXIII{ & 89.5 & 67.8} & 90.7 & 67.5 \colGemmaXXVII{ & 90.9 & 68.1} & 92.7 & 77.9 \\
    \ourcolor
    $v_m$ (\jlist) + $h_m$ (\ours) &  & \textbf{92.3} & \textbf{77.9} & \textbf{94.0} & \textbf{79.0} & \textbf{95.5} & \textbf{85.4} \colLLaVAXIII{ & \textbf{92.3} & \textbf{75.6}} & \textbf{94.3} & \textbf{79.0} \colGemmaXXVII{ & \textbf{94.1} & \textbf{78.1}} & \textbf{95.6} & \textbf{86.1} \\
    \bottomrule
  \end{tabular}}
  \vspace{-0.4cm}
\end{table*}

\section{Experiments}
\label{sec:experiments}

\tit{Evaluated models}
We evaluate three MLLM families with distinct visual tokenization and attention, at two scales each: 
\textit{(i)} LLaVA-1.5 (7B and 13B)~\cite{liu2024improved} (576 visual tokens); 
\textit{(ii)} Gemma-3 (4B-it and 12B-it)~\cite{gemma3} (256 visual tokens); and 
\textit{(iii)} Qwen3.5 (4B and 9B)~\cite{qwen35} (dynamic $\frac{h}{32}{\times}\frac{w}{32}$ grid). 

\subsection{Evaluating Visual Lens Readouts}
\label{sec:exp_lens}

\tit{Evaluation protocol}
We measure whether lens readouts are grounded in the image by checking whether the tokens decoded at each visual patch name the objects that the patch depicts.
On 500 COCO~\cite{lin2014coco} validation images, we assign to each patch the ground-truth classes whose instance mask covers at least 50\% of it, and decode the patch at every layer with each lens.
A (patch, class) pair is a hit at rank $k$ if the top-$k$ most probable tokens contain a single-token form of the class $c$ (in any capitalization) or of one of its synonyms in the CHAIR list~\cite{rohrbach2018chair}, or, when neither exists, any sub-token of $c$. We report \textbf{Pass@$k$} ($k=10$), the fraction of (patch, class) pairs that are hits at each layer (\cref{sec:suppl_impl_lens}).

\tit{Lens baselines}
We compare \jlist against the training-free \emph{Logit Lens}~\cite{nostalgebraist2020logitlens} ($T_l(h) = h$), \emph{EmbedLens}~\cite{fan2026embedlens}, which ranks the vocabulary by the cosine similarity between $h$ and the rows of the input embedding matrix, and the \emph{Tuned Lens}~\cite{belrose2023tunedlens}, which learns an affine translator $T_l(h) = h + A_l h + b_l$ to match the model's final-layer distribution at the same token position; we train two Tuned Lens variants on visual tokens (\emph{image}) and assistant tokens (\emph{response}), respectively. 
To ablate the choice of source and target sets ($\mathcal{S} \to \mathcal{T}$) in Eq.~\eqref{eq:jlens}, we also evaluate the text-only J-Lens~\cite{gurnee2026workspace} fitted on web-text (\emph{text $\to$ text}, \jtxt), as well as multimodal estimators fitted on assistant tokens (\emph{response $\to$ response}), the full sequence (\emph{all $\to$ all}), or visual tokens alone (\emph{image $\to$ image}), and the caption-fitted \jimg (\emph{image $\to$ response}).

\tit{Fitting details}
To compute exact Jacobians in Eq.~\eqref{eq:jlens}, we backpropagate through each model's native multimodal forward pass, with target sequences $\mathcal{T}(x)$ generated greedily.
For the lens evaluation, all Jacobian lenses are fitted on 50 COCO images per model across all layers simultaneously with block size $b = 16$, while Tuned Lens baselines~\cite{belrose2023tunedlens} are trained via KL distillation on 200 images.
Fitting corpus, sink detection and precision are detailed in \cref{sec:suppl_impl_lens}, the effect of the number of fitting images in \cref{sec:suppl_lens_scaling}.

\tit{Results}
We report in \cref{tab:design_space}, for the smaller model of each family, the mean Pass@10 over all layers (\emph{All}) and over the first half of the network (\emph{Early}), and in \cref{fig:seg_layers} the layer-wise curves of all six models.
As it can be seen, the Logit Lens fails in early layers ($1.6$--$1.8$\% \emph{Early}) and becomes competitive only near the output, confirming that intermediate visual representations are not aligned with $W_U$.
EmbedLens reads visual tokens only on LLaVA-1.5 ($15.6$\% \emph{All} on the 7B, flat across depth), and remains at $0.0$--$2.7$\% on Gemma-3-4B and Qwen3.5-4B.
Lenses estimated on text sources (\jtxt and \emph{response $\to$ response}) behave similarly to the Logit Lens ($0.1$--$3.4$\% \emph{Early}): as argued in \cref{sec:jimage}, the lens must be fitted on visual states.
However, using final-layer visual states as targets also limits the readouts: the Jacobian fitted on visual tokens alone (\emph{image $\to$ image}) or on the full sequence (\emph{all $\to$ all}) stays at $5.8$--$16.7$\% \emph{All}, and the Tuned Lens trained on them (\emph{Tuned Lens, image}) remains below \jlist on all three models despite using more fitting images, since visual positions are not supervised.

Decoupling visual sources from supervised response targets (\emph{image $\to$ response}, \jimg) raises \emph{All} Pass@10 to $21.2$\%, $17.6$\%, and $13.0$\% on LLaVA-1.5-7B, Gemma-3-4B, and Qwen3.5-4B, respectively, and \emph{Early} by $14$--$19$ points over \jtxt.
Fitting on object lists further improves the readouts ($+2.1$ to $+4.3$ \emph{All} over \jimg). \jlist achieves the best \emph{Early} Pass@10 on LLaVA-1.5-7B and Gemma-3-4B ($22.5$\% and $22.7$\%) and is on par with the best on Qwen3.5-4B ($20.9$\% vs.\ $21.0$\%). It reaches up to $24.4$\% \emph{All}, exceeded only on LLaVA by the response Tuned Lens, which stays $\le 11.5$\% elsewhere. \jlist also dominates the early and middle layers in \cref{fig:seg_layers} across all architectures and scales.
Notably, subsampling random target positions to control for their number (\emph{$+$~random targets}) has minimal impact ($\le 0.9$ points \emph{All}) once the prompt is fixed: we thus attribute the advantage of \jlist to the higher density of visually grounded tokens in the object lists.
Finally, \jlist drops sharply in the last layers of all models, where visual states barely influence the response. An in-depth analysis is shown in \cref{sec:suppl_late}.
\begin{table*}[t]
  \centering
  \caption{\textbf{Out-of-domain hallucination detection.} Every learned detector is fitted on COCO and applied zero-shot to Objects365 and to Pascal VOC 2012. AUROC over all mentions. Best in \textbf{bold}, second best \underline{underlined}.}
  \label{tab:ood}
  \vspace{-0.2cm}
  \resizebox{\textwidth}{!}{%
  \setlength{\tabcolsep}{12.57pt}
  \begin{tabular}{@{}l *{12}{c}<{\tabedge}@{}}
    \toprule
    & \multicolumn{6}{c}{Objects365} & \multicolumn{6}{c}{Pascal VOC} \\
    \cmidrule(lr){2-7}\cmidrule(l){8-13}
    \colLLaVAXIII{& \multicolumn{2}{c}{LLaVA-1.5} & \multicolumn{2}{c}{Gemma-3} & \multicolumn{2}{c}{Qwen3.5} & \multicolumn{2}{c}{LLaVA-1.5} & \multicolumn{2}{c}{Gemma-3} & \multicolumn{2}{c}{Qwen3.5} \\
    \cmidrule(lr){2-3}\cmidrule(lr){4-5}\cmidrule(lr){6-7}\cmidrule(lr){8-9}\cmidrule(lr){10-11}\cmidrule(l){12-13}}
    \colGemmaXXVII{& \multicolumn{1}{c}{LLaVA-1.5} & \multicolumn{3}{c}{Gemma-3} & \multicolumn{2}{c}{Qwen3.5} & \multicolumn{1}{c}{LLaVA-1.5} & \multicolumn{3}{c}{Gemma-3} & \multicolumn{2}{c}{Qwen3.5} \\
    \cmidrule(lr){2-2}\cmidrule(lr){3-5}\cmidrule(lr){6-7}\cmidrule(lr){8-8}\cmidrule(lr){9-11}\cmidrule(l){12-13}}
    Method & 7B\colLLaVAXIII{ & 13B} & 4B & 12B\colGemmaXXVII{ & 27B} & 4B & 9B & 7B\colLLaVAXIII{ & 13B} & 4B & 12B\colGemmaXXVII{ & 27B} & 4B & 9B \\
    \midrule
    \groupcolor
    \multicolumn{13}{@{}l}{\textit{Zero-shot methods}} \\
    ProjectAway~\cite{jiang2025projectaway} & 69.3 \colLLaVAXIII{ & 66.8} & 59.3 & 61.3 \colGemmaXXVII{ & 65.5} & 66.0 & 66.3 & 68.1 \colLLaVAXIII{ & 67.1} & 59.8 & 63.7 \colGemmaXXVII{ & \notrun} & 63.3 & 63.5 \\
    Contextual lens~\cite{phukan2025contextuallens} & 75.7 \colLLaVAXIII{ & 75.7} & 73.1 & 70.1 \colGemmaXXVII{ & 69.7} & 77.9 & 77.2 & 84.7 \colLLaVAXIII{ & 81.9} & 71.2 & 77.3 \colGemmaXXVII{ & \notrun} & 75.1 & 74.6 \\
    GLSim~\cite{glsim} & 70.1 \colLLaVAXIII{ & 70.0} & 61.5 & 64.0 \colGemmaXXVII{ & 67.1} & 64.5 & 66.4 & 84.1 \colLLaVAXIII{ & 82.6} & 70.2 & 73.8 \colGemmaXXVII{ & \notrun} & 64.6 & 72.9 \\
    PAS~\cite{hoangxuan2025pas} & 71.5 \colLLaVAXIII{ & 69.4} & 56.4 & 57.9 \colGemmaXXVII{ & 60.7} & 60.7 & 60.8 & 80.5 \colLLaVAXIII{ & 80.1} & 67.4 & 70.0 \colGemmaXXVII{ & \notrun} & 66.1 & 65.9 \\
    InsLen~\cite{lai2026inslen} & 69.9 \colLLaVAXIII{ & 69.4} & 46.4 & 51.9 \colGemmaXXVII{ & 60.2} & 67.0 & 64.4 & 83.5 \colLLaVAXIII{ & 85.5} & 47.2 & 59.4 \colGemmaXXVII{ & \notrun} & 76.8 & 75.1 \\
    VisER~\cite{hasanebrahimi2026viser} & 73.1 \colLLaVAXIII{ & 73.3} & 59.9 & 61.5 \colGemmaXXVII{ & 65.0} & 62.2 & 63.3 & 76.4 \colLLaVAXIII{ & 75.5} & 58.4 & 64.1 \colGemmaXXVII{ & \notrun} & 62.3 & 62.4 \\
    \midrule
    \groupcolor
    \multicolumn{13}{@{}l}{\textit{Learned methods}} \\
    MetaToken~\cite{fieback2024metatoken} & 76.3 \colLLaVAXIII{ & 75.4} & 71.4 & 70.7 \colGemmaXXVII{ & 72.2} & 70.9 & 72.3 & 84.2 \colLLaVAXIII{ & 85.2} & 76.6 & 74.2 \colGemmaXXVII{ & \notrun} & 74.0 & 74.3 \\
    HIRE (router)~\cite{suo2026hire} & 68.5 \colLLaVAXIII{ & 66.7} & 51.9 & 58.0 \colGemmaXXVII{ & 42.1} & 46.1 & 45.6 & 81.0 \colLLaVAXIII{ & 76.9} & 44.3 & 68.6 \colGemmaXXVII{ & \notrun} & 55.2 & 60.5 \\
    Overthinking~\cite{shoby2026overthinking} & 76.4 \colLLaVAXIII{ & 74.6} & 68.9 & 69.7 \colGemmaXXVII{ & 68.9} & 63.3 & 68.3 & 85.7 \colLLaVAXIII{ & 85.4} & 79.2 & 79.3 \colGemmaXXVII{ & \notrun} & 72.9 & 73.2 \\
    VIB-Probe~\cite{zhang2026vibprobe} & 78.1 \colLLaVAXIII{ & 78.3} & \sbest{79.2} & \sbest{80.8} \colGemmaXXVII{ & 78.8} & \sbest{81.4} & \sbest{81.9} & 87.7 \colLLaVAXIII{ & 88.7} & \sbest{89.6} & 87.1 \colGemmaXXVII{ & \notrun} & \sbest{90.9} & 88.6 \\
    HaloProbe~\cite{zohrabi2026haloprobe} & 79.5 \colLLaVAXIII{ & 77.6} & 78.4 & 77.0 \colGemmaXXVII{ & 77.3} & 81.2 & 80.1 & 88.0 \colLLaVAXIII{ & 86.9} & 85.9 & 85.8 \colGemmaXXVII{ & \notrun} & 87.4 & 88.7 \\
    TruthLens~\cite{wu2026truthlens} & 78.8 \colLLaVAXIII{ & \sbest{78.4}} & 75.5 & 79.8 \colGemmaXXVII{ & \sbest{80.9}} & 79.2 & 79.5 & \textbf{91.8} \colLLaVAXIII{ & \sbest{91.9}} & 87.9 & 89.2 \colGemmaXXVII{ & \notrun} & 89.0 & \sbest{89.4} \\
    UniProbe~\cite{samuel2026uniprobe} & \sbest{79.9} \colLLaVAXIII{ & 77.8} & 77.0 & 79.2 \colGemmaXXVII{ & 80.0} & 80.4 & 79.6 & 88.3 \colLLaVAXIII{ & 89.8} & 89.5 & \sbest{89.9} \colGemmaXXVII{ & \notrun} & 88.5 & 88.7 \\
    CADMP~\cite{wen2026cadmp} & 72.1 \colLLaVAXIII{ & 70.9} & 67.8 & 69.2 \colGemmaXXVII{ & 68.5} & 62.9 & 63.2 & 83.2 \colLLaVAXIII{ & 83.0} & 77.3 & 77.1 \colGemmaXXVII{ & \notrun} & 67.6 & 64.2 \\
    \midrule
    \ourcolor
    $v_m$ (\jlist) + $h_m$ (\ours) & \textbf{83.9} \colLLaVAXIII{ & \textbf{82.3}} & \textbf{82.7} & \textbf{82.4} \colGemmaXXVII{ & \textbf{83.9}} & \textbf{85.8} & \textbf{85.2} & \sbest{91.5} \colLLaVAXIII{ & \textbf{92.1}} & \textbf{93.5} & \textbf{94.5} \colGemmaXXVII{ & \notrun} & \textbf{94.9} & \textbf{94.1} \\
    \bottomrule
  \end{tabular}}
  \vspace{-0.4cm}
\end{table*}

\subsection{Hallucination Detection}
\label{sec:exp_hall}
\label{sec:exp_hall_res}

\tit{Benchmarks and evaluation protocol}
Following the evaluation protocol of GLSim~\cite{glsim}, we generate image descriptions on COCO~\cite{lin2014coco} using 500 images as our calibration set both to train the logistic classifier and to select the PCA hyperparameters. A disjoint set of 5,000 images is used for testing (prompt and decoding settings in \cref{sec:suppl_impl_detector}). 
Ground-truth labels are assigned via CHAIR~\cite{rohrbach2018chair}, which maps mentions to the 80 COCO categories through a canonical synonym list and flags a mention as hallucinated if its category is absent from both segmentation and caption annotations. 
To evaluate zero-shot out-of-domain generalization, we apply the detector trained on the 500 COCO calibration images without refitting either the lens or the classifier to two additional benchmarks: \textit{(i)} \textbf{Objects365}~\cite{shao2019objects365}, using the 5,000 test images and CHAIR-style evaluator from TruthLens~\cite{wu2026truthlens} spanning 365 fine-grained categories; and \textit{(ii)} \textbf{Pascal VOC}~\cite{everingham2010pascal}, using all 5,823 images of the VOC 2012 \texttt{val} split as in PAS~\cite{hoangxuan2025pas}, with the CHAIR evaluator restricted to the 20 VOC classes and their object annotations. Results on AMBER~\cite{wang2023amber} are in \cref{sec:suppl_amber}. 
Across all datasets, we report area under the ROC curve (AUROC) over all mentions, complemented on COCO by the area under the precision-recall curve (AUPR, hallucinations as the positive class). Hallucinated mentions constitute 16--22\% of total mentions on COCO, 35--40\% on Objects365, and 18--27\% on Pascal VOC across models.

\tit{Competitors}
We compare against fourteen detectors published between 2025 and 2026.
\emph{Zero-shot methods} score the visual evidence for a mention without training: ProjectAway~\cite{jiang2025projectaway}, Contextual lens~\cite{phukan2025contextuallens}, GLSim~\cite{glsim}, PAS~\cite{hoangxuan2025pas}, InsLen~\cite{lai2026inslen} and VisER~\cite{hasanebrahimi2026viser}.
\emph{Learned methods} train a classifier on output statistics or internal states: MetaToken~\cite{fieback2024metatoken}, HIRE~\cite{suo2026hire}, Overthinking~\cite{shoby2026overthinking}, VIB-Probe~\cite{zhang2026vibprobe}, HaloProbe~\cite{zohrabi2026haloprobe}, TruthLens~\cite{wu2026truthlens}, UniProbe~\cite{samuel2026uniprobe} and CADMP~\cite{wen2026cadmp}.
Their implementation and hyperparameters are detailed in \cref{sec:suppl_competitors}.

\tit{Training details}
\ours is fitted on the mentions of the 500 calibration images, which also select its hyperparameters; \jlist itself is fitted once per model on 100 unlabeled COCO images.
To compare at equal supervision, every learned competitor whose recipe allows it is refitted on the same calibration mentions.
The two exceptions are TruthLens~\cite{wu2026truthlens} and HIRE~\cite{suo2026hire}, which fine-tune components of the model and are retrained on each MLLM with their authors' recipe and data: 4,000 COCO images for TruthLens and 8,000 COCO images for the HIRE router.
Zero-shot methods also choose their hyperparameters on the calibration images themselves.
Further implementation details of the classifier are provided in \cref{sec:suppl_impl_detector}.

\begin{figure*}[t]
  \centering
  \includegraphics[width=\textwidth]{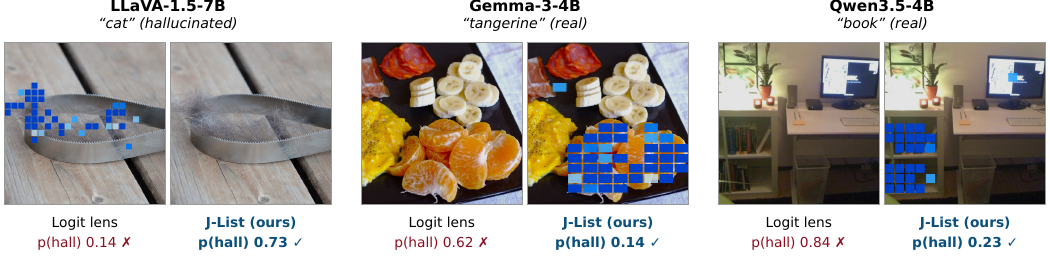}
  \vspace{-0.6cm}
  \caption{\textbf{Qualitative examples.} For each mention, the visual tokens where the word is in the top-5 decoded by the Logit Lens (left) or \jlist (right) at any layer (darker: higher rank). Below each map, \ours's hallucination probability with that lens.}
  \label{fig:qual_main}
  \vspace{-0.4cm}
\end{figure*}
\begin{table}[t]
  \centering
  \caption{\textbf{Feature ablation.} AUROC on COCO, adding the \jlist visual-evidence features of \cref{sec:detector} one group at a time to $h_m$: peak visual probability $c_m$ (\cref{eq:co}), top-1 and rank-weighted top-5 patch counts (\cref{eq:spatial_counters}), and finally the two flags. Best in \textbf{bold}.}
  \label{tab:feature_ablation}
  \vspace{-0.2cm}
  \resizebox{\columnwidth}{!}{%
  \setlength{\tabcolsep}{2.02pt}
  \begin{tabular}{@{}l ccc<{\tabedge}@{}}
    \toprule
    Features & LLaVA-1.5-7B & Gemma-3-4B & Qwen3.5-4B \\
    \midrule
    $h_m$ & 91.3 & 90.9 & 93.2 \\
    $+$ $c_m$ & 91.9 & 91.2 & 93.4 \\
    $+$ top-1 counts $\tilde{N}_1$ & 92.2 & 93.4 & 95.0 \\
    $+$ top-5 counts $\tilde{N}_5$ & \textbf{92.3} & 93.4 & 95.1 \\
    \ourcolor
    $+$ flags (= $v_m$ (\jlist) + $h_m$) & \textbf{92.3} & \textbf{94.0} & \textbf{95.5} \\
    \bottomrule
  \end{tabular}}
  \vspace{-0.4cm}
\end{table}

\begin{figure}[t]
  \centering
  \includegraphics[width=\columnwidth]{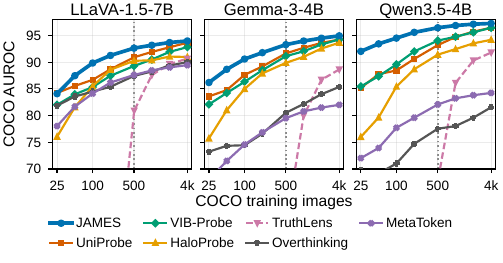}
  \vspace{-0.6cm}
  \caption{\textbf{Label efficiency against the competitors.} AUROC on held-out COCO as a function of the number of training images (log scale) for trained detectors.}
  \label{fig:scaling_comp}
  \vspace{-0.4cm}
\end{figure}

\tit{In-domain results on COCO} 
\cref{tab:coco_venue} reports in-domain hallucination detection results on COCO across six MLLMs. First, inspecting the lens-based probes that rely exclusively on visual evidence features ($v_m$), we observe that detection performance mirrors the semantic segmentation quality established in \cref{tab:design_space}. Specifically, replacing standard readouts such as the Logit Lens or the Tuned Lens with \jtxt yields moderate gains on most models, while our visually grounded \jlist achieves the strongest standalone AUROC across all six models (up to $93.3$ AUROC and $79.5$ AUPR on Qwen3.5-4B). Notably, $v_m$ (\jlist) alone already outperforms all zero-shot baselines by a wide margin ($+3.7$ to $+12.5$ AUROC over the strongest zero-shot competitor) and matches or surpasses several learned detectors trained on internal states. This confirms that a more accurate visual lens directly translates into substantial gains in hallucination detection. Pairing \jlist visual evidence ($v_m$) with the text-side decoding state ($h_m$) brings a further gain across every architecture ($+2.2$ to $+4.0$ AUROC and $+5.9$ to $+13.9$ AUPR over $v_m$ alone). In particular \ours reaches $92.3$ AUROC on both LLaVA-1.5 scales, $94.0$ / $94.3$ on Gemma-3, and $95.5$ / $95.6$ on Qwen3.5, consistently outperforming all $14$ zero-shot and learned competitors in both AUROC and AUPR, by $+1.1$ to $+2.6$ AUROC and $+5.3$ to $+9.9$ AUPR over the best one. This confirms that $v_m$ and $h_m$ carry complementary information.
On reasoning models, \jlist also complements reasoning-trace readouts (\cref{sec:suppl_reasoning}).

\tit{Out-of-domain generalization} 
To test whether these gains stem from genuine visual grounding rather than dataset-specific priors, \cref{tab:ood} evaluates all detectors transferred zero-shot from COCO to Objects365 and Pascal VOC (AMBER in \cref{sec:suppl_amber}). Under distribution shift, existing learned probes suffer noticeable performance degradation or fail to generalize consistently across model families. Zero-shot methods lag further behind, never exceeding $77.9$ AUROC on Objects365. In contrast, \ours keeps a clear lead on both benchmarks. On the challenging, fine-grained Objects365 dataset ($365$ classes), \ours outperforms the strongest competitor on all six models by $+1.6$ to $+4.4$ AUROC (reaching $83.9$ on LLaVA-1.5-7B, $82.7$ on Gemma-3-4B, and $85.8$ on Qwen3.5-4B). Similarly, on Pascal VOC, \ours achieves the highest AUROC on five out of six models (TruthLens has a marginal $0.3$ lead on LLaVA-1.5-7B), widening the margin over the best baseline to $+3.9$ / $+4.6$ points on Gemma-3 and $+4.0$ / $+4.7$ on Qwen3.5. We attribute this transfer to two factors: \textit{(i)} the localization accuracy of \jlist, which extracts object-level visual support that does not depend on the training domain, and \textit{(ii)} the complementarity between multi-layer visual evidence ($v_m$) and the textual decoding state ($h_m$).
Qualitatively, in \cref{fig:qual_main}, \jlist decodes mentioned objects on patches that depict them and finds no support for hallucinated ones, whereas the Logit Lens reads the word on unrelated patches or misses the object altogether (see also~\cref{sec:suppl_qualitative}).
\tit{Label efficiency} 
\Cref{fig:scaling_comp} evaluates detection as the training budget grows from $N=25$ to $4{,}000$ labeled COCO images. \ours is more sample-efficient than the learned probes, which degrade markedly when supervision is scarce. With just $N=100$ images, \ours already achieves $89.8$--$94.5$ AUROC on COCO, outperforming the best competitor at the same budget by $+3.0$ to $+4.9$ AUROC points and beating several baselines trained on $500$--$4{,}000$ images. The lead persists up to $N=4{,}000$ ($+0.4$ to $+0.8$). \Cref{sec:suppl_classifier} repeats this analysis with four non-linear classifiers, with no clear gain over logistic regression.

\tit{Feature ablation}
In \cref{tab:feature_ablation}, we assess the contribution of each visual-evidence component in $v_m$ (\cref{sec:detector}) on COCO.
While $h_m$ alone already provides a competitive baseline ($90.9$--$93.2$ AUROC), incorporating the peak visual probability $c_m$ brings a consistent initial gain ($+0.2$ to $+0.6$), as it verifies whether at least one image patch strongly encodes the mentioned concept.
However, the largest gain comes from the spatial coverage counters $\tilde{N}_1$ ($+2.2$ AUROC on Gemma-3 and $+1.6$ on Qwen3.5), since measuring the extent of an object readout across the patch grid is more informative than a single peak.
Adding the rank-weighted top-5 counters $\tilde{N}_5$ and the vocabulary flags further refines the representation (up to $+0.6$), allowing the classifier to adjust for multi-token mentions. Furthermore,
\cref{sec:suppl_synonyms} separates the contributions of lexical and synonym sets.
\section{Conclusion}
\label{sec:conclusion}
We introduced \jlist, a Jacobian lens that decodes intermediate visual tokens via their causal sensitivity on supervised outputs, and \ours, a lightweight hallucination detector pairing this multi-layer evidence with the mention's textual decoding state. Across six MLLMs, \ours sets a new state of the art on COCO and transfers out of domain, showing that visual and language-side signals are  complementary.
\section*{LLM Usage Statement}
\label{sec:llm_statement}

We used Claude (Anthropic) and ChatGPT (OpenAI) for code review and as support for literature search, and Gemini (Google) for manuscript revision, limited to grammar correction, rephrasing, and aesthetic improvements to figures and tables. All ideas, experiments, results, and claims were produced and verified by the authors, who take full responsibility for the content.

\section*{Acknowledgments}
\label{sec:ack}

Marcella Cornia and Lorenzo Baraldi acknowledge funding from the EU Horizon project ELLIOT (GA No. 101214398).

{
    \small
    \bibliographystyle{ieeenat_fullname}
    \bibliography{bibliography}
}

\clearpage
\maketitlesupplementary
\appendix

\section{Additional Implementation Details}
\label{sec:suppl_impl}
This section details the implementation choices underlying \cref{sec:method,sec:experiments}: how \jlist is fitted and evaluated (\cref{sec:suppl_impl_lens}), how the features of our detector are computed and its classifier is trained (\cref{sec:suppl_impl_detector}), and how each competitor is run under our evaluation protocol (\cref{sec:suppl_competitors}).

\subsection{\jlist: Fitting and Evaluation}
\label{sec:suppl_impl_lens}

\tinytit{Visual sinks}
Visual sinks are identified independently at every source layer $l$: an image position $k$ is a sink at layer $l$ if its residual norm $\lVert h_l[k] \rVert_2$ exceeds $10\times$ the median norm over all the image positions of the same image at that layer.
Sinks are removed from $\mathcal{S}(x)$ at that layer only and just for lens fitting: activations are untouched in the forward pass.
They are rare: on average 2.0 to 3.4 tokens out of all image positions, depending on the model.

\tit{Fitting details}
\jlist is fitted on the model's own answers to the instruction ``\emph{List all the objects in this image, separated by commas.}'', decoded greedily with at most 96 new tokens.
For hallucination detection, \jlist is fitted on the same 100 COCO images on every backbone.
\Cref{tab:fit_positions} reports, for each model, the total number of source and target positions that \jlist averages over on these images (Qwen3.5's dynamic grid yields 80--400 visual tokens per image).
Following~\cite{gurnee2026workspace}, the target is the final-layer residual stream before the final normalization, and all source layers are fitted jointly with a single set of backward passes per image.
The forward and backward passes run in each model's native precision (fp16 for LLaVA-1.5, bf16 for Gemma-3 and Qwen3.5), while the Jacobian rows are averaged over source positions and accumulated in fp32.

\tit{Segmentation evaluation}
To assign classes to visual tokens, each ground-truth instance mask is passed through the same geometric transform as the image, and its coverage of a token is the fraction of that token's pixel cell it covers.
For LLaVA-1.5 the mask goes through the model's own image processor (resize and $336{\times}336$ center crop) and is average-pooled over the $24{\times}24$ grid of $14$-pixel patches.
For Gemma-3 it is resized to $896{\times}896$ and pooled over the $16{\times}16$ token grid (56-pixel cells).
For Qwen3.5 it is resized, with its aspect ratio kept, to the model's dynamic grid and pooled over the $32{\times}32$-pixel cell of each visual token.
A class is assigned to a token when its coverage is at least $50\%$.
Tokens flagged as sinks at any layer are excluded from scoring.
The evaluation images are drawn at random from the COCO validation set. \Cref{fig:seg_layers} and \cref{tab:design_space} report the mean over two independent draws of 500 images each.
The Tuned Lens baselines start from the Logit Lens ($A_l = 0$, $b_l = 0$) and are trained on 200 images with AdamW~\cite{loshchilov2019adamw} (learning rate $10^{-3}$ decayed linearly to zero, weight decay $10^{-3}$) for 250 full-batch steps, \ie 250 epochs.

\begin{table}[t]
  \centering
  \caption{\textbf{Positions used to fit \jlist.} Total number of source (visual) and target (response) positions over the 100 fitting images.}
  \label{tab:fit_positions}
  \vspace{-0.2cm}
  \resizebox{\columnwidth}{!}{%
  \setlength{\tabcolsep}{5.26pt}
  \begin{tabular}{@{}l@{\hspace{2.2cm}}cc<{\tabedge}@{}}
    \toprule
    Model & Source positions & Target positions \\
    \midrule
    LLaVA-1.5-7B  & 57.3k & 7.7k \\
    LLaVA-1.5-13B & 57.3k & 4.9k \\
    Gemma-3-4B    & 25.4k & 5.2k \\
    Gemma-3-12B   & 25.4k & 5.0k \\
    Qwen3.5-4B    & 26.5k & 4.2k \\
    Qwen3.5-9B    & 26.5k & 6.1k \\
    \bottomrule
  \end{tabular}}
  \vspace{-0.2cm}
\end{table}

\begin{table}[t]
  \centering
  \caption{\textbf{Selected hyperparameters of $h_m$.} Layer $l^*$ (out of $L$ layer outputs) and number of principal components $q$, chosen by image-grouped 5-fold cross-validation on the 500 COCO calibration images, and total dimension of $[v_m, h_m]$.}
  \label{tab:hm_hparams}
  \vspace{-0.2cm}
  \resizebox{\columnwidth}{!}{%
  \setlength{\tabcolsep}{14.26pt} 
  \begin{tabular}{@{}lcccc<{\tabedge}@{}}
    \toprule
    Model & $L$ & $l^*$ & $q$ & $\dim [v_m, h_m]$ \\
    \midrule
    LLaVA-1.5-7B  & 32 & 14 & 93 & 255 \\
    LLaVA-1.5-13B & 40 & 15 & 256 & 458 \\
    Gemma-3-4B    & 34 & 21 & 93 & 265 \\
    Gemma-3-12B   & 48 & 20 & 256 & 498 \\
    Qwen3.5-4B    & 32 & 12 & 93 & 255 \\
    Qwen3.5-9B    & 32 & 12 & 93 & 255 \\
    \bottomrule
  \end{tabular}}
  \vspace{-0.4cm}
\end{table}

\subsection{Detector: Features and Evaluation}
\label{sec:suppl_impl_detector}

\tinytit{Visual evidence features $v_m$}
Like previous detectors~\cite{glsim, jiang2025projectaway}, we take as mentions the object words that the CHAIR evaluator~\cite{rohrbach2018chair} recognizes in the generated caption, along with its synonym list.
Each distinct word is kept once per caption and located at its first occurrence.
A vocabulary token matches a word if, after removing the word-start marker and lowercasing, it is alphabetic, at least two characters long, and equal to the word or to its singular form; this merges the variants with and without a leading space, capitalized and lowercase forms, and plurals.
The lexical set $V_m$ contains the tokens that match the mention word.
The synonym set $S_m$ contains the tokens that match any single-word synonym of the mention.
$c^{(l)}_m$ is read for the first generated sub-token $s_m$ (probability clipped at $10^{-12}$), and all layer-wise features are computed at every layer output $l = 1, \dots, L$, thus skipping input embeddings.
With the two flags, $v_m$ has $5L + 2$ dimensions: 162 features for LLaVA-1.5-7B, Qwen3.5-4B and Qwen3.5-9B, 202 for LLaVA-1.5-13B, 172 for Gemma-3-4B and 242 for Gemma-3-12B.

\tit{Decoding-state features}
$h_m$ is the residual-stream state at the position of $s_m$.
For each candidate layer $l^* \in \{0, \dots, L\}$ and dimensionality $q \in \{32, 93, 256\}$, we fit a PCA on the states of all calibration mentions, train a logistic regression on the first $q$ components, and score it by 5-fold cross-validation on the calibration mentions.
The pair with the highest mean validation AUROC is kept, and the PCA is refitted on all calibration mentions with that setup.
\Cref{tab:hm_hparams} reports the selected values.
The search lands on $q = 93$ for four of the six models and on $q = 256$ for LLaVA-1.5-13B and Gemma-3-12B, and always on an intermediate layer, between 38\% and 62\% of the depth.

\tit{Hallucination classifier}
The features are standardized with the mean and variance of the calibration mentions, and the logistic regression is fitted with an $\ell_2$ penalty and no class reweighting.
Its inverse regularization strength is selected from $C \in \{10^{-4}, 10^{-3}, 10^{-2}, 10^{-1}, 1, 10\}$ by the same image-grouped 5-fold cross-validation on the calibration mentions (mean validation AUROC), and the classifier is then refitted on all calibration mentions.

\tit{Generation}
Following~\cite{glsim}, every model describes each image with the prompt ``Describe the given image in detail.'', sampling at temperature 0.1 with up to 512 new tokens.
Detectors are then all run on the same generated captions and therefore on the same set of mentions.

\subsection{Hallucination Detection Comparison}
\label{sec:suppl_competitors}
All competitors are run on the same captions and mentions as our detector, and scored on the same 5,000 test images.
Learned detectors are fitted on the 500 calibration images unless stated otherwise, and use the official released implementations if available.
On Qwen3.5, whose Gated-DeltaNet layers have no softmax attention, attention-based features are computed on its full-attention layers only.

\tit{ProjectAway~\cite{jiang2025projectaway}}
The method scores mentions via internal confidence: the maximum, over layers and image positions, of the logit-lens probability of the mention's sub-tokens.

\begin{figure}[t]
  \centering
  \includegraphics[width=\columnwidth]{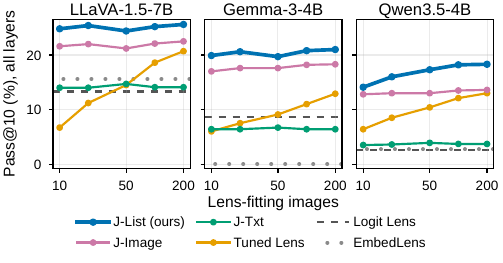}
  \vspace{-0.7cm}
  \caption{\textbf{Lens-fitting scalability.} Pass@10 (\%) of the segmentation evaluation (\cref{sec:exp_lens}), averaged over all layers (\emph{All} in \cref{tab:design_space}), as a function of the number of COCO images used to fit each lens (log scale): \jlist, \jimg, \jtxt and the Tuned Lens trained on visual tokens. Grey, for reference: the Logit Lens (dashed) and EmbedLens~\cite{fan2026embedlens} (dotted), which are not fitted. \Cref{tab:design_space} uses 50 images for the Jacobian lenses and 200 for the Tuned Lens.}
  \label{fig:lens_scaling}
  \vspace{-0.3cm}
\end{figure}

\tit{Contextual lens~\cite{phukan2025contextuallens}}
The score is the maximum cosine similarity, over image positions, between the contextual state of the mention (mean over its sub-tokens) and the image-token states.
The method needs one (image layer, text layer) pair, which we select on the calibration images.

\tit{GLSim~\cite{glsim}}
The score combines a global term $G$ (similarity of the mention with the last prompt state) and a local term $L$ (similarity with its top-$K$ patches ranked by the Logit Lens) as $w\,G + (1-w)\,L$.
We use the last two hidden states as $(l, l')$, $w = 0.6$ and $K = 32$.

\tit{PAS~\cite{hoangxuan2025pas}}
The score is the attention of the query predicting the mention onto the previously generated tokens, read at the first decoder layer. It is summed over this prefix and averaged over the attention heads, with no normalization.

\tit{InsLen~\cite{lai2026inslen}}
Image states (final layer) and instruction states (second-last layer) are ranked by their LM-head probability of the mention; the local term is the cosine similarity between the state predicting the mention (second-last layer) and its top-$K$ image states, the context term its proximity to the mean of the top-$m$ instruction states, both scaled by the mention's probability on the instruction.
We use temperature $\tau = 10$, $K = 32$, $m = 4$, $\alpha = 2$, weights $0.4$ and $0.6$ for local and context, first sub-token of the mention.

\begin{figure*}[t]
  \centering
  \includegraphics[width=\textwidth]{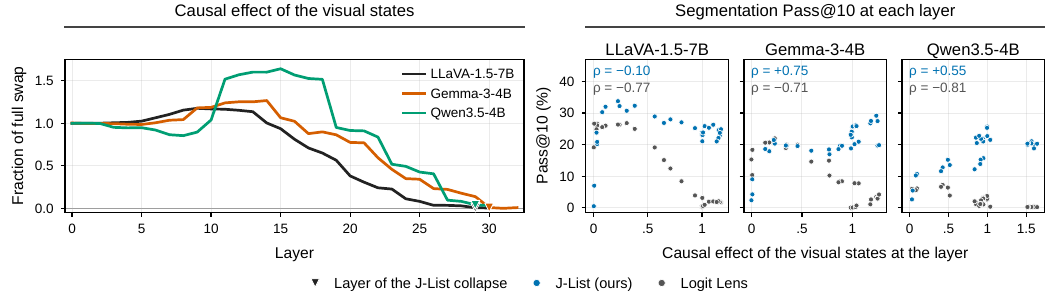}
  \vspace{-0.7cm}
  \caption{\textbf{Causal effect of image tokens at every LLM layer and its correlation with \jlist readout performance.} Left: content shift at real mentions when visual states at layer $l$ are replaced with those of an image with disjoint objects, as a fraction of the full swap at the input. Triangles: layer where the \jlist Pass@10 of \cref{fig:seg_layers} collapses. Right: one point per layer with its causal effect from the left panel on the x axis, and the Pass@10 of the lens at that layer, as in \cref{sec:exp_lens}, on the y axis.}
  \label{fig:late_swap}
  \vspace{-0.3cm}
\end{figure*}

\tit{VisER~\cite{hasanebrahimi2026viser}}
No official implementation is provided, so we reimplement the method.
We use $\alpha = 0.4$ and a prefix top-$k$ of $10$; the scale $\tau$ is set without labels from calibration images, ranging between $0.92$ and $3.50$ across models.

\tit{MetaToken~\cite{fieback2024metatoken}}
The method fits a logistic regression on hand-crafted features per mention: ten scalar features plus the attention of each head of the last decoder layer on the image tokens.
The logistic regression hyperparameter choice follows the protocol of our detector: standardized features, $\ell_2$ penalty, and $C \in \{10^{-4}, \dots, 10\}$ selected on the calibration set via cross-validation.

\tit{HIRE~\cite{suo2026hire}}
We adapt the router, trained by DPO on the outcomes of latent edits, as a predictor of the hallucination risk of a token, and we use its logit at the mention token as the score.
We train the router on each MLLM with the authors' recipe: 8,000 COCO \texttt{train2014} images with 10 random-edit candidates each, for 100 DPO epochs.

\tit{Overthinking~\cite{shoby2026overthinking}}
For each layer, the method computes the entropy of the logit-lens distribution and the attention of the predicting query onto the image and the text tokens.
It adds the overthinking score (mean entropy times the fraction of distinct layer-wise top-1 tokens) and a repetition flag. Among the three classifiers proposed in the original paper, we keep logistic regression, with $C \in \{10^{-3}, \dots, 10\}$ selected on the calibration mentions, as it performs best in our evaluation setting on all six models.

\tit{VIB-Probe~\cite{zhang2026vibprobe}}
No official implementation is provided, so we reimplement the method.
A variational information bottleneck probe reads the outputs of all attention heads of all layers before the output projection $W^O$, at the last sub-token of the mention.
The probe is an MLP with hidden sizes 1024/512/256, two residual blocks and a Gaussian bottleneck with $d_z = 256$, trained with BCE plus a $\beta$-weighted KL term, with $\beta$ warmed up to $3\cdot 10^{-4}$, and AdamW with learning rate $2\cdot 10^{-5}$.
We use per-feature standardization, batch size 32, a 10-epoch $\beta$ warm-up, weight decay $0.01$, and up to 100 epochs with early stopping (patience 15) on 20\% of the calibration images.

\tit{HaloProbe~\cite{zohrabi2026haloprobe}}
An MLP on attention and logit features, trained balanced across position and repetition, is combined with a linear prior on these biases into a posterior.
We use hidden size 256, Adam~\cite{kingma2015adam} with learning rate $10^{-3}$ and weight decay $10^{-3}$, 10 epochs, batch size 128, and 10 position strata given by quantiles of the calibration set.

\tit{TruthLens~\cite{wu2026truthlens}}
A LoRA adapter teaches the model to emit a truthfulness score through the log-probability of a special token, read at the position predicting the mention.
We retrain it on each MLLM: LoRA rank 8 and $\alpha = 16$, learning rate $5\cdot 10^{-5}$ with cosine schedule, 2 epochs, $\beta = 0.05$, $c_{\text{ref}} = -28$, KL to the frozen model with weight 1.
The exact training set is not released, so we sample 8 captions for each of 4,000 random COCO train images.

\tit{UniProbe~\cite{samuel2026uniprobe}}
No official implementation is provided, so we reimplement the method.
A graph is built from one intermediate layer, with tokens as nodes and the strongest attention links as edges, and is classified by a typed GNN followed by a ViT layer over the image nodes and a BiGRU~\cite{cho-2014-learning} over the response.
Following the official recipe, we use hidden size 256, dropout $0.2 / 0.1$, Adam with learning rate $10^{-3}$ and weight decay $10^{-4}$, 8 epochs, while the read-out layer is selected by cross-validation on the calibration mentions.

\tit{CADMP~\cite{wen2026cadmp}}
No official implementation is provided, so we reimplement the method.
It measures how the attention onto the image drifts across layers. The top 30\% of pixels are masked with gray (value 128), and the features are $[K, P_{\text{orig}}, P_{\text{masked}}, P_{\text{orig}} - P_{\text{masked}}]$, fed to an MLP with hidden sizes 128/64, batch normalization, ReLU and dropout 0.3.
Training uses AdamW with learning rate $5\cdot 10^{-4}$ and weight decay $10^{-4}$, batch size 128, and early stopping.

\begin{table}[t]
  \centering
  \caption{\textbf{Dependence on lexical and synonym lists.} AUROC on COCO, adding the \jlist visual evidence features of \cref{sec:detector} to the decoding-state features $h_m$: first the peak visual probability $c_m$ (\cref{eq:co}) and the spatial coverage counters on the lexical set, $\tilde{N}_{1,5}(V_m)$ (\cref{eq:spatial_counters}); then the counters on the synonym set, $\tilde{N}_{1,5}(S_m)$. Best in \textbf{bold}.}
  \label{tab:synonym_ablation}
  \vspace{-0.2cm}
  \resizebox{\columnwidth}{!}{%
  \setlength{\tabcolsep}{9.95pt}
  \begin{tabular}{@{}l ccc<{\tabedge}@{}}
    \toprule
    Features & LLaVA-1.5-7B & Gemma-3-4B & Qwen3.5-4B \\
    \midrule
    $h_m$ & 91.3 & 90.9 & 93.2 \\
    $+$ $c_m$, $\tilde{N}_{1,5}(V_m)$ & 91.9 & 91.8 & 93.8 \\
    \ourcolor
    $+$ $\tilde{N}_{1,5}(S_m)$ & \textbf{92.3} & \textbf{94.0} & \textbf{95.5} \\
    \bottomrule
  \end{tabular}}
  \vspace{-0.4cm}
\end{table}

\section{Additional Quantitative Results}
\label{sec:suppl_quant}
This section reports additional quantitative results that complement \cref{sec:experiments}.
We first study the lens itself: how many images are needed to fit it (\cref{sec:suppl_lens_scaling}) and, through a causal analysis, why \jlist degrades in the last layers (\cref{sec:suppl_late}).
We then turn to the detector: we ablate the token sets used by the spatial coverage counters (\cref{sec:suppl_synonyms}), assess its zero-shot transfer to AMBER (\cref{sec:suppl_amber}), and compare it with non-linear classifiers (\cref{sec:suppl_classifier}).
Finally, we apply the lens to the reasoning trace of Qwen3.5 (\cref{sec:suppl_reasoning}).

\begin{figure*}[t]
  \centering
  \includegraphics[width=\textwidth]{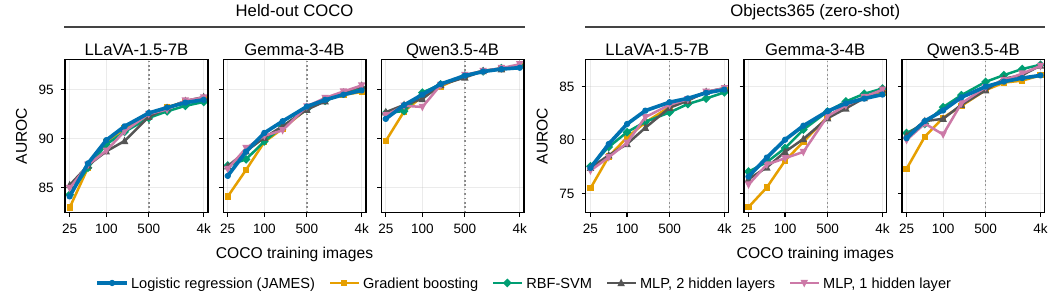}
  \vspace{-0.6cm}
  \caption{\textbf{Label efficiency of $v_m$ (\jlist) + $h_m$.} AUROC over all mentions as a function of the number of COCO training images (log scale), on held-out COCO (left) and applied zero-shot to Objects365 (right), for five classifiers on the same features. Dotted line: the 500 calibration images of our standard protocol.}
  \label{fig:label_eff}
  \vspace{-0.3cm}
\end{figure*}

\subsection{Number of Lens-Fitting Images}
\label{sec:suppl_lens_scaling}
\Cref{fig:lens_scaling} shows the across-layers average Pass@10 segmentation results of \cref{tab:design_space} with lenses fitted on 10 to 200 COCO images.
Jacobian lenses are highly sample-efficient, reaching near-convergence with just 10 images (24.8\% Pass@10 for \jlist on LLaVA-1.5-7B). Across fitting budgets, the performance gaps between \jtxt, \jimg, and \jlist remain consistent on LLaVA and Gemma, while the advantage of \jlist even widens on Qwen3.5-4B (+4.2 points from 10 to 200 images).
On the other hand, the distillation-trained Tuned Lens yields poor results under scarce supervision, dropping as low as 6.0\% at 10 images on Gemma-3-4B, and requires substantially more samples to improve, yet fails to match \jlist even at 200 images.

\subsection{Causal Role of Visual States}
\label{sec:suppl_late}
To understand why \jlist collapses in the last layers, we measure how much the visual states at each layer influence the generated caption (\cref{fig:late_swap}, left). We use a separate set of 200 COCO images per model and generate the captions with greedy decoding. At the output of decoder layer $l$, we replace the visual states of the image with those of a second image, drawn at random among the images whose ground-truth COCO classes are all different from those of the first one. At the position that predicts each real CHAIR mention, we then measure the content shift. Let $\mathcal{M}$ be the real CHAIR mentions of the caption, and let $\mathcal{O}_1$ and $\mathcal{O}_2$ be the object tokens of the classes of the first and second image, respectively, namely the first token of every CHAIR synonym. For a mention $m$, we denote by $P_m(\mathcal{O})$ the probability mass assigned to $\mathcal{O}$ at the position that predicts $m$, and by $P^{(l)}_m(\mathcal{O})$ the same mass after the swap at layer $l$. The content shift of the swap is
\begin{equation}
    S^{(l)} = \sum_{m \in \mathcal{M}} \left( \log\frac{P^{(l)}_m(\mathcal{O}_2)}{P_m(\mathcal{O}_2)} - \log\frac{P^{(l)}_m(\mathcal{O}_1)}{P_m(\mathcal{O}_1)} \right).
    \label{eq:content_shift}
\end{equation}
We report the causal effect of layer $l$ as $S^{(l)} / S^{(\mathrm{in})}$, where $S^{(\mathrm{in})}$ is the shift obtained when the second image is swapped in at the input, so all curves start at 1.

Results are shown in \cref{fig:late_swap}, left. On all models, the effect gradually decreases in the second half of the LLM and reaches zero in the last layers: at these depths, replacing the image has almost no causal effect on the response. Since the lens is fitted by averaging the causal influence of the visual tokens at each layer on the response, its readouts are weak at these depths simply because this influence is negligible.

\tit{Causal effect and readout quality}
By construction, the quality of the \jlist readouts at a given layer is therefore tied to the importance of that layer in determining the response, a property that proves highly valuable for hallucination detection. To verify this, we correlate the quality of the readouts at each layer to the causal effect of the visual states at that layer (\cref{fig:late_swap}, right). We measure the quality of the readouts at layer $l$ with the Pass@10 of the segmentation evaluation (\cref{sec:exp_lens}). Each point corresponds to one layer, with its causal effect from the left panel on the $x$ axis and its Pass@10 on the $y$ axis, and $\rho$ is the Spearman correlation between the two across the layers of the model.
For the Logit Lens, the correlation is strongly negative on all models ($\rho=-0.77$, $-0.71$, and $-0.81$): it reads best the states that matter least and poorly those that matter most. \jlist shows the opposite behavior on Gemma-3-4B and Qwen3.5-4B, with a clearly positive correlation ($\rho=+0.75$ and $+0.55$), while it is flat on LLaVA-1.5-7B ($\rho=-0.10$). As a result, \jlist reads the most influential states far better than the Logit Lens, further justifying the better downstream hallucination detection results.

\subsection{Lexical and Synonym Token Sets}
\label{sec:suppl_synonyms}
The spatial coverage counters of \cref{sec:detector} are evaluated on two token sets: the mention's lexical set $V_m$ and the synonym set $S_m$ of its CHAIR category.
\Cref{tab:synonym_ablation} isolates their contributions, starting from the decoding-state features $h_m$ alone (91.3 / 90.9 / 93.2 AUROC on LLaVA / Gemma / Qwen).
Adding the peak visual probability $c_m$ and the lexical counters $\tilde{N}_{1,5}(V_m)$ yields consistent gains (+0.6 / +0.9 / +0.6), already outperforming the best baseline of \cref{tab:coco_venue} across all models (90.8 / 91.4 / 93.0).
Including the synonym counters $\tilde{N}_{1,5}(S_m)$ completes the detector and brings a further +0.4 / +2.2 / +1.7 boost. This gain is most pronounced on Gemma and Qwen, where both $V_m$ and $S_m$ are almost always non-empty, whereas on LLaVA a third of the mentions fall back to $V_m = \{s_m\}$ with $S_m = \emptyset$.

\subsection{Out-of-Domain Detection on AMBER}
\label{sec:suppl_amber}
\Cref{tab:ood_amber} applies the detectors of \cref{tab:ood}, fitted on the 500 COCO calibration images, zero-shot to all 1,004 images of the generative split of AMBER~\cite{wang2023amber}, labeled with its native object annotations and evaluator; hallucinated mentions are 11--23\% of all mentions across models.
Despite the shift in image domain and object vocabulary, our detector ranks first on five out of six models (86.6--90.2 AUROC), outperforming the strongest competitor by +1.5 to +3.6 points, and is a close second on Gemma-3-12B (88.9 vs.\ 89.2).
Notably, while the runner-up varies across architectures, combining $v_m$ and $h_m$ generalizes consistently across all model families and scales.
Together with Objects365 and Pascal VOC (\cref{tab:ood}), our detector is therefore first or a close second on every model and out-of-domain benchmark.

\begin{table}[t]
  \centering
  \caption{\textbf{Out-of-domain detection on AMBER.} The detectors of \cref{tab:ood}, fitted on COCO, applied zero-shot to the generative task of AMBER~\cite{wang2023amber} (1,004 images) with its native object annotations and evaluator. AUROC over all mentions. Best in \textbf{bold}, second best \underline{underlined}.}
  \label{tab:ood_amber}
  \vspace{-0.2cm}
  \resizebox{\columnwidth}{!}{%
  \setlength{\tabcolsep}{7.24pt}
  \begin{tabular}{@{}l *{6}{c}<{\tabedge}@{}}
    \toprule
    \colLLaVAXIII{& \multicolumn{2}{c}{LLaVA-1.5} & \multicolumn{2}{c}{Gemma-3} & \multicolumn{2}{c}{Qwen3.5} \\
    \cmidrule(lr){2-3}\cmidrule(lr){4-5}\cmidrule(l){6-7}}
    \colGemmaXXVII{& \multicolumn{1}{c}{LLaVA-1.5} & \multicolumn{3}{c}{Gemma-3} & \multicolumn{2}{c}{Qwen3.5} \\
    \cmidrule(lr){2-2}\cmidrule(lr){3-5}\cmidrule(l){6-7}}
    Method & 7B\colLLaVAXIII{ & 13B} & 4B & 12B\colGemmaXXVII{ & 27B} & 4B & 9B \\
    \midrule
    \groupcolor
    \multicolumn{7}{@{}l}{\textit{Zero-shot methods}} \\
    ProjectAway~\cite{jiang2025projectaway} & 85.1 \colLLaVAXIII{ & 80.5} & 69.9 & 71.3 \colGemmaXXVII{ & 74.6} & 72.3 & 70.8 \\
    Contextual lens~\cite{phukan2025contextuallens} & 84.9 \colLLaVAXIII{ & 83.8} & 82.3 & 79.4 \colGemmaXXVII{ & 80.3} & 83.9 & 84.2 \\
    GLSim~\cite{glsim} & 85.7 \colLLaVAXIII{ & 85.1} & 81.9 & 79.0 \colGemmaXXVII{ & 79.3} & 75.2 & 75.9 \\
    PAS~\cite{hoangxuan2025pas} & 80.2 \colLLaVAXIII{ & 80.4} & 66.4 & 71.1 \colGemmaXXVII{ & 72.1} & 68.1 & 69.7 \\
    InsLen~\cite{lai2026inslen} & 80.3 \colLLaVAXIII{ & 80.5} & 49.3 & 57.8 \colGemmaXXVII{ & 59.5} & 78.2 & 75.4 \\
    VisER~\cite{hasanebrahimi2026viser} & 84.0 \colLLaVAXIII{ & 86.1} & 69.0 & 72.1 \colGemmaXXVII{ & 74.5} & 66.8 & 68.4 \\
    \midrule
    \groupcolor
    \multicolumn{7}{@{}l}{\textit{Learned methods}} \\
    MetaToken~\cite{fieback2024metatoken} & 81.7 \colLLaVAXIII{ & 85.9} & 81.3 & 82.8 \colGemmaXXVII{ & 78.0} & 82.3 & 82.9 \\
    HIRE (router)~\cite{suo2026hire} & 76.5 \colLLaVAXIII{ & 73.7} & 46.0 & 60.2 \colGemmaXXVII{ & 44.5} & 44.7 & 50.3 \\
    Overthinking~\cite{shoby2026overthinking} & 84.0 \colLLaVAXIII{ & 82.7} & 78.6 & 78.7 \colGemmaXXVII{ & 76.1} & 70.8 & 77.1 \\
    VIB-Probe~\cite{zhang2026vibprobe} & 86.3 \colLLaVAXIII{ & 83.8} & 82.6 & 86.3 \colGemmaXXVII{ & 84.7} & \sbest{85.9} & \sbest{86.1} \\
    HaloProbe~\cite{zohrabi2026haloprobe} & 88.3 \colLLaVAXIII{ & \sbest{88.3}} & 82.3 & 86.1 \colGemmaXXVII{ & 81.8} & 84.3 & 83.1 \\
    TruthLens~\cite{wu2026truthlens} & 86.5 \colLLaVAXIII{ & 86.9} & 80.5 & 82.5 \colGemmaXXVII{ & 81.7} & 80.7 & 83.3 \\
    UniProbe~\cite{samuel2026uniprobe} & \sbest{88.4} \colLLaVAXIII{ & 82.7} & \sbest{85.1} & \textbf{89.2} \colGemmaXXVII{ & \sbest{85.1}} & 81.9 & 83.4 \\
    CADMP~\cite{wen2026cadmp} & 80.6 \colLLaVAXIII{ & 80.5} & 75.6 & 79.1 \colGemmaXXVII{ & 76.7} & 72.4 & 69.3 \\
    \midrule
    \ourcolor
    $v_m$ (\jlist) + $h_m$ (\ours) & \textbf{90.1} \colLLaVAXIII{ & \textbf{90.2}} & \textbf{86.6} & \sbest{88.9} \colGemmaXXVII{ & \textbf{88.5}} & \textbf{89.5} & \textbf{88.7} \\
    \bottomrule
  \end{tabular}}
  \vspace{-0.4cm}
\end{table}

\subsection{Choice of Classifier}
\label{sec:suppl_classifier}
\Cref{fig:label_eff} compares five classifiers: logistic regression, gradient-boosted trees, RBF-SVM, and MLPs with one or two hidden layers, all fitted on the same $v_m + h_m$ features from 25 to 4,000 COCO training images.
Across both held-out COCO and Objects365, all classifiers yield very close results from $N=500$ onward (staying within 0.7 and 1.1 AUROC points, respectively), with logistic regression frequently ranking first, especially at low and intermediate sample budgets.
The lack of substantial gains from non-linear models indicates that \ours features are already largely linearly separable, leaving no meaningful advantage of complex classifiers over a simple logistic regression.

\subsection{Grounding on the Reasoning Trace}
\label{sec:suppl_reasoning}
We next investigate whether, in models with reasoning capabilities, visual grounding can be assessed on the reasoning trace rather than only on the readings of the image itself. To this end, we generate captions with thinking enabled on our 5{,}000 test images, and train logistic regression classifiers on features $v_m$ extracted from the reasoning traces with the standard textual J-Lens (\jtxt), with fitting following the protocol described in \cref{sec:exp_hall}.
As shown in \cref{tab:reasoning_trace}, reasoning-trace features alone achieve an AUROC of 90.9 and 90.8 on Qwen3.5-4B and Qwen3.5-9B, respectively, remaining below the visual evidence (\jlist: 92.8 and 92.2).
Concatenating the two sources outperforms either one alone, reaching 93.4 and 93.2. This corresponds to a gain of 2.5 and 2.4 points over the reasoning trace, and of 0.6 and 1.0 points over the visual evidence, suggesting that the two signals are partly complementary.
Finally, adding $h_m$ to the training features yields a further gain, for the best overall results reaching 95.4 and 95.5 AUROC.

\begin{table}[t]
  \centering
  \caption{\textbf{Lens on the reasoning trace.} AUROC over all mentions of Qwen3.5-4B and Qwen3.5-9B with thinking enabled, on COCO. $v_m$ (\jlist) are the visual evidence features of \cref{sec:detector} read by \jlist on the image tokens, $v_m$ (\jtxt) the same features read by \jtxt on the tokens of the reasoning trace; $h_m$ are the decoding-state features (\cref{sec:detector}). Best in \textbf{bold}.}
  \label{tab:reasoning_trace}
  \vspace{-0.2cm}
  \resizebox{\columnwidth}{!}{%
  \setlength{\tabcolsep}{16.29pt}
  \begin{tabular}{@{}lcc<{\tabedge}@{}}
    \toprule
    Features & Qwen3.5-4B & Qwen3.5-9B \\
    \midrule
    $v_m$ (\jlist) & 92.8 & 92.2 \\
    $v_m$ (\jtxt) & 90.9 & 90.8 \\
    $v_m$ (\jlist) $+$ $v_m$ (\jtxt) & 93.4 & 93.2 \\
    $v_m$ (\jlist) $+$ $v_m$ (\jtxt) $+$ $h_m$ & \textbf{95.4} & \textbf{95.5} \\
    \bottomrule
  \end{tabular}}
  \vspace{-0.4cm}
\end{table}

\begin{figure*}[t]
  \centering
  \includegraphics[width=\textwidth]{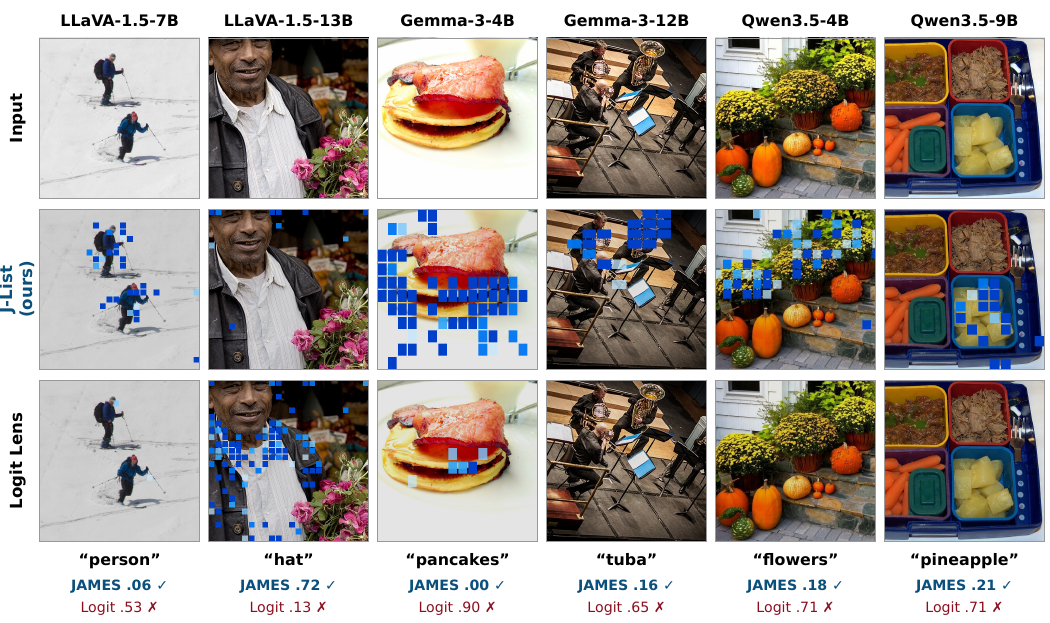}
  \vspace{-0.6cm}
  \caption{\textbf{Qualitative examples.} For a mention per model, the original image (top) and the visual tokens on which the mentioned word is among the top-5 tokens decoded by \jlist (middle) or by the Logit Lens (bottom) at any layer (darker: higher rank). Below: probability of hallucination given by our detector \ours and by \ours equipped with Logit Lens.}
  \label{fig:qualitative}
  \vspace{-0.3cm}
\end{figure*}

\section{Limitations and Discussion}
\label{sec:suppl_limitations}
\tinytit{A linear, dataset-averaged lens}
\jlist is a single linear map per layer, obtained by averaging Jacobians over a small set of images, which is what makes it cheap to fit (\cref{sec:suppl_lens_scaling}).
It therefore captures how visual states shape the response on average, not the input-specific, non-linear computation of a given image.
The readout is informative only where visual states causally influence the output: in the last layers this influence vanishes and the lens degrades with it (\cref{sec:suppl_late}).

\tit{A prompt-agnostic readout}
\jlist decodes the visual states into a generic readout of what each image patch contains: it is fitted once per model and is not tailored to the prompt, so it is agnostic to what the request asks or focuses on.
Therefore, when the request focuses on relations between objects, actions, or abstract and non-visible concepts, the answer is not something that a patch readout can extract.
Conditioning the readout on the prompt is a natural future direction to cover these cases.

\tit{Evaluation bounded by the annotations}
Like all the detectors we compare with, \ours is trained and evaluated on mentions that an annotated vocabulary can label: CHAIR on COCO, and the native annotations of Objects365, Pascal VOC and AMBER.
Mentions outside these vocabularies are neither supervised nor assessed.
Two results suggest that the detector does not depend on a specific vocabulary: it transfers zero-shot to datasets with different categories (\cref{tab:ood,tab:ood_amber}), and the features computed on the mention's own tokens already outperform the best baseline without any synonym list (\cref{tab:synonym_ablation}).
Measuring it on fully open-vocabulary mentions, however, requires annotations that current benchmarks do not provide.

\section{Qualitative Examples}
\label{sec:suppl_qualitative}
\Cref{fig:qualitative} compares \ours against the same classifier equipped with a Logit Lens on one example per model. 
On the hallucinated mention (\emph{hat}), the Logit Lens produces spurious activations across the image patches, whereas \jlist finds almost no visual support. Conversely, for the five ground-truth objects, \jlist accurately localizes each target while the Logit Lens fails to elicit any meaningful signal.
Two examples highlight the precision of our readout. 
In the \emph{pineapple} example (Qwen3.5-9B), where a lunch box contains several foods side by side, \jlist isolates the exact compartment holding the pineapple chunks without bleeding into adjacent items. 
In the \emph{tuba} example (Gemma-3-12B), \jlist successfully resolves a fine-grained category occupying only a small fraction of the image. 
In both cases, the Logit Lens yields flat maps, causing its detector to misclassify valid mentions as hallucinations (scoring .71 and .65, compared to .21 and .16 for \ours).

\end{document}